\documentclass{midl}
\input{glyphtounicode}\pdfgentounicode=1
\pdfglyphtounicode{summationtext}{2211}\pdfglyphtounicode{summationdisplay}{2211}\pdfglyphtounicode{parenleftbig}{0028}\pdfglyphtounicode{parenrightbig}{0029}\pdfglyphtounicode{bracketleftbig}{005B}\pdfglyphtounicode{bracketrightbig}{005D}\pdfglyphtounicode{braceleftbig}{007B}\pdfglyphtounicode{bracerightbig}{007D}\pdfglyphtounicode{parenleftBig}{0028}\pdfglyphtounicode{parenrightBig}{0029}\pdfglyphtounicode{bracketleftBig}{005B}\pdfglyphtounicode{bracketrightBig}{005D}\pdfglyphtounicode{braceleftBig}{007B}\pdfglyphtounicode{bracerightBig}{007D}\pdfglyphtounicode{parenleftbigg}{0028}\pdfglyphtounicode{parenrightbigg}{0029}\pdfglyphtounicode{bracketleftbigg}{005B}\pdfglyphtounicode{bracketrightbigg}{005D}\pdfglyphtounicode{braceleftbigg}{007B}\pdfglyphtounicode{bracerightbigg}{007D}\pdfglyphtounicode{parenleftBigg}{0028}\pdfglyphtounicode{parenrightBigg}{0029}\pdfglyphtounicode{bracketleftBigg}{005B}\pdfglyphtounicode{bracketrightBigg}{005D}\pdfglyphtounicode{braceleftBigg}{007B}\pdfglyphtounicode{bracerightBigg}{007D}

\usepackage{booktabs}
\usepackage{array}
\usepackage{longtable}
\usepackage{float}
\usepackage{graphicx}
\usepackage{xcolor}
\usepackage{xspace}
\usepackage{enumitem}
\usepackage{amsmath,amssymb}

\newcommand{\etal}{et al.\xspace}
\newcommand{\Deltafit}{\Delta_{\mathrm{fit}}}
\newcommand{\Deltabb}{\Delta_{\mathrm{bb}}}
\newcommand{\AUROC}{\mathrm{AUROC}}

\title[Group overlap miscalibrates deployment monitors]{Your OOD Monitor Has Seen These
Patients: Group Overlap Miscalibrates Deployment Monitors in Medical Imaging}

\midlauthor{\Name{Duc-Vinh Tran} \Email{vinh.td225538@sis.hust.edu.vn} \\
\Name{Quyet-Thang Huynh}\nametag{\thanks{Corresponding author}} \Email{thang.huynhquyet@hust.edu.vn}\\
\addr School of Information and Communication Technology, Hanoi University of Science and Technology,\\
Hanoi 100000, Vietnam}

\begin{document}
\makeatletter
\renewcommand\ps@jmlrtps{\let\@mkboth\@gobbletwo\def\@oddhead{}\def\@evenhead{}%
  \def\@oddfoot{\hfil\thepage\hfil}\def\@evenfoot{\hfil\thepage\hfil}}
\makeatother
\maketitle
\pagestyle{plain}

\begin{abstract}
Out-of-distribution (OOD) detectors and conformal monitors for medical AI raise an alarm when
a score falls below a threshold, which is set to accept, say, $95\%$ of in-distribution (ID)
inputs. On new capsule-endoscopy videos, a Mahalanobis monitor whose
threshold should flag $5\%$ of ID frames flags about $37\%$ of them. Its threshold was set on
videos the model and score were fitted on. Advice to split by patient usually
targets the model. The score leaks as well: a score fitted on training patients
ranks them as more typical, even on a frozen foundation model. A fine-tuned backbone adds a
second channel, which separates from a placebo on seven of the eight datasets (four development, four additional) where the classifier passes an accuracy gate, five after Bonferroni correction. Across
eight development datasets, a Mahalanobis threshold set on seen patients flags $7$--$37\%$ of ID
images from new patients where each contributes many images (except foundation models on
brain MRI). On ISIC 2019 the threshold flags too few. Setting the threshold on patients held out of both model
and score brings median coverage to $94$--$96\%$ in all 16 combinations of dataset, backbone and
score. On BRACS and Cholec80, two additional datasets, it gives $95\%$ for the models that pass an
accuracy gate. A single calibration can fall well short. The 5th
percentile over calibration draws is $0.61$ for Camelyon17 CNNs and $0.75$ for capsule CNNs, and
with every video weighted equally capsule coverage is $0.91$. The within-patient correlation of
alarms predicts this spread to within a factor of about 1.5 when one score serves all splits.
Thresholds should be set on patients unseen by both model and score, and their spread across
calibration draws and patients should be reported.
\end{abstract}


\section{Introduction}
\label{sec:intro}

On new capsule-endoscopy videos, a monitor whose threshold promises a false alarm on $5\%$ of
in-distribution (ID) frames raises one on about $37\%$ of them (median CNN with Mahalanobis; \sectionref{sec:res-threshold}).
Such monitors, out-of-distribution (OOD) detectors or conformal scores, flag inputs unlike the
training data for human
review~\cite{hendrycks2017baseline,lee2018mahalanobis,sun2022knn,gutbrod2025openmibood}.
Each acts through a threshold chosen so that a target share of ID inputs, typically $95\%$, passes.
On new patients this threshold sets two clinical rates: the share of ID cases that raise a false
alarm and the share of OOD cases that pass unflagged.
The usual advice to split by patient is aimed at the model. A monitor also fits a score on training features, and its threshold inherits every patient that score has seen, even when the backbone is a frozen foundation model (FM). We measure this scorer channel and the backbone channel separately, and show that a threshold set on held-out patients still gives coverage that varies widely between calibrations. A deploying team therefore needs patients held out from both model and score, repeated calibration draws and a report of the spread (\sectionref{sec:fix}). \looseness=-1

Standard splits often place the same patient, slide, lesion or video on both sides of this
calibration. The WILDS Camelyon17
\texttt{\detokenize{id_val}} split is drawn from the training slides~\cite{koh2021wilds}. The de-facto
splits of DermaMNIST, ISIC 2019 and Kermany OCT share lesions or
patients~\cite{abhishek2025dermamnist,tampu2022kermany}, and capsule-endoscopy benchmarks split
by frame instead of by video~\cite{li2023capsule,elghany2024capsule}. Even OpenMIBOOD, whose ID test
splits are group-disjoint, draws $79$--$83\%$ of three covariate-shifted ID lists from training videos or
subjects~\cite{gutbrod2025openmibood} (Appendix~\ref{app:audit}). In an exploratory,
single-coder audit of 24 recent papers, about half do not state the split unit for at least
one dataset; this concerns reporting and does not show leakage (Appendix~\ref{app:survey}). A threshold validated on such a split
reports the false-alarm rate on patients the monitor has already seen. \looseness=-1

For classifiers, such overlap is known to
inflate accuracy~\cite{bussola2021tiles,yagis2021mri,varoquaux2022failures,kapoor2023leakage},
and audits now report it in pathology benchmarks~\cite{zhang2026wsileak}. Conformal methods for
grouped data restore coverage in theory~\cite{dunn2022hierarchical,lee2026hierarchical}, and
medical conformal studies report failures under shift and for
subgroups~\cite{mehrtens2025pitfalls}. Closest to our question, \citet{he2026pathosafe} show on one malaria-microscopy benchmark
that slide clustering widens the spread of a slide-disjoint threshold's coverage.
To our knowledge, no study has measured across datasets whether calibrating on patients
the monitor has already seen biases its threshold, or through which route. Calibrating on
held-out groups is the obvious remedy, but its cost and failure points for fitted monitors have not been measured either. \looseness=-1

A monitor can see the evaluation patients through two channels. In the \emph{backbone channel}, its backbone was
trained on them. In the \emph{scorer channel}, its score is fitted on training features, such as class means and covariances, a
nearest-neighbour bank or a principal subspace, that contain those patients again. The
scorer channel stays open with a frozen FM, now the default
recipe in computational pathology~\cite{chen2024uni,lu2024conch}. Both channels make seen
patients look more typical than new ones, so a threshold tuned on
them (V0) is miscalibrated for new patients. A monitor that will only ever see the patients it was built on is right to use
the overlapping split. Our target is new patients. Because a monitor acts on images, the primary measure is pooled
image-level coverage; coverage with every patient weighted equally is secondary. \looseness=-1

\begin{figure}[t]
\centering
\includegraphics[width=\linewidth]{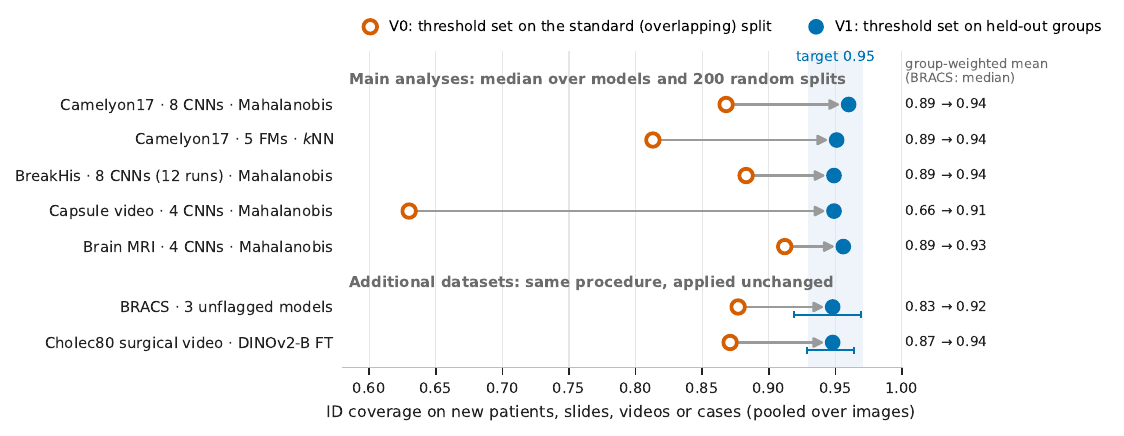}
\caption{A $95\%$ threshold set on patients the monitor has already seen (V0, open) accepts too few ID images from new patients. On capsule video it accepts $63\%$ of the ID frames of a new video: about 37 of every 100 raise an alarm instead of 5 (a per-frame rate; workload was not measured). Set on held-out patients (V1, filled), the median returns to target. Each row: coverage on new groups, median over models of each model's median over 200 group splits.
Right column: group-weighted coverage (mean over models and splits; for BRACS, patient-weighted median).
Whiskers (BRACS and Cholec80): 5th and 95th percentiles of V1 coverage over the 200 random splits of unseen groups into calibration and test groups (median over models); they show the spread of single calibrations and are not confidence intervals or standard errors. Rows for additional datasets: Mahalanobis. Cholec80: fine-tuned DINOv2-B, median over the four of five seeds that pass the accuracy gate (\sectionref{sec:fix}). More rows: \figureref{fig:hero-side}.}
\label{fig:hero}
\end{figure}

We measure this on eight medical datasets across six modalities. Camelyon17 uses 13 backbones (8 fine-tuned CNNs, 5 frozen
FMs), as do the BreakHis threshold analyses and its OOD ladder of near to far OOD sets; the other datasets use fewer. We also rerun three published methods under patient-level splits and test the
remedy on six further datasets from pathology, retinal OCT, colonoscopy and surgical video. \figureref{fig:hero} shows
that the alarm rate is biased and that it also depends on which patients end up in calibration. \tableref{tab:protocol} lists what the backbone and the scorer have seen in
each test; it and all tables from \tableref{tab:camelyon} and figures from \figureref{fig:hero-side} on are in the appendix. This validation study proposes no new method; it ends in a rule that a deploying team can apply. \looseness=-1

\paragraph{Contributions.}
\begin{enumerate}[leftmargin=*,itemsep=1pt,topsep=2pt]
\item \textbf{Two channels bias seen-patient thresholds} (Sections~\ref{sec:res-threshold}, \ref{sec:res-channels} and~\ref{sec:mechanism}). Where each patient contributes many images, a $95\%$ Mahalanobis threshold set on the standard split flags $7$--$37\%$ of ID images from new patients (except FMs on brain MRI). The score's own fit contributes, also on frozen FMs, and so does the backbone, against a placebo. A first-order model of the scorer channel ranks where the effect is large.
\item \textbf{Held-out calibration and its remaining spread} (\sectionref{sec:fix}). Setting the threshold on held-out patients brings median coverage to $94$--$96\%$. Single calibrations still vary widely, and the within-patient correlation of alarms, measured before deployment, predicts the typical spread. We turn this into a practical rule and measure its cost.
\item \textbf{Consequences for benchmarks} (\sectionref{sec:res-conclusions}). On BreakHis, Mahalanobis is the best detector in all 60 scorer-channel cells under the leaky split and in 1 of 60 under a patient-level split. A published pathology benchmark's recommended detector loses its resolved lead. We release \texttt{crossfit-ood}
  (\url{https://github.com/TranDucVinh-20225538/crossfit-ood}).
\end{enumerate}

\section{Related work}
\label{sec:related}

\paragraph{Post hoc OOD detection and its benchmarks.}
Scores read logits (MSP~\cite{hendrycks2017baseline}, ODIN~\cite{liang2018odin},
Energy~\cite{liu2020energy}), fit statistics on training features
(Mahalanobis~\cite{lee2018mahalanobis}, $k$NN~\cite{sun2022knn}, ViM~\cite{wang2022vim})
or clip activations (ReAct~\cite{sun2021react}). OpenOOD~\cite{yang2022openood,yang2024openood},
OpenMIBOOD~\cite{gutbrod2025openmibood}, pathology benchmarks~\cite{oh2024pathood} and
FD-Shifts~\cite{jaeger2023fdshifts} compare them on a designated ID split and report
AUROC or FPR at a fixed TPR, rarely the coverage of a deployed threshold on
new patients. \looseness=-1

\paragraph{Group leakage in medical imaging.}
Tile-, slice- and image-level splits have inflated reported performance in
histopathology~\cite{bussola2021tiles}, MRI~\cite{yagis2021mri} and OCT~\cite{tampu2022kermany}.
Analyses of dermatology datasets have documented train--test leakage and other
data-quality problems~\cite{abhishek2025dermamnist}. More broadly, methodological failures and leakage
threaten reproducibility~\cite{varoquaux2022failures,kapoor2023leakage}. Site signatures are
decodable from pathology features~\cite{howard2021site}; pathology foundation models encode
the medical centre more strongly than tissue or cancer type~\cite{dejong2025centers}; and an
audit of whole-slide question-answering benchmarks finds near-complete case overlap and
patient and site identity linearly decodable from FM features~\cite{zhang2026wsileak}. These works study the classifier. For a monitor, the closest work is \citet{he2026pathosafe}: on
one malaria-microscopy benchmark, slide clustering breaks a cell-level risk certificate for
OOD abstention, and the cell-level coverage of a slide-disjoint threshold falls below
target in 98 of 200 re-splits. Their calibration slides are disjoint from training, so, like our V1 analysis, they measure
the spread of a correctly split threshold. The bias of a threshold
calibrated on seen groups is left open; we measure it on eight datasets, in both directions and
through each channel. \looseness=-1

\paragraph{Conformal calibration with grouped data.}
A threshold at a quantile of held-out ID scores is a split-conformal test whose guarantee
rests on exchangeability~\cite{bates2023outliers,angelopoulos2023gentle} and degrades under
shift~\cite{tibshirani2019covariate,barber2023beyond}, including in medical
imaging~\cite{mehrtens2025pitfalls}; on prostate biopsies, conformal coverage drops on
cohorts outside the calibration set, mainly through disagreement between
pathologists~\cite{boman2026conformal}. Hierarchical conformal methods restore coverage when
calibration data contain several samples per group~\cite{dunn2022hierarchical,lee2026hierarchical}.
They assume the calibration groups are exchangeable with new ones; the leaky split breaks
that assumption because the monitor was fitted on the calibration groups, which is why our
remedy holds groups out of fitting as well as of calibration. We check that remedy
empirically. For scores not fitted on the calibration groups, clustering cuts a quantile threshold's effective sample size to the number of groups under within-group duplication~\cite{ramos2026transported} and inflates its large-sample coverage variance by the \emph{design effect} $1+(m-1)\rho_I(p)$ for groups of size $m$, where $\rho_I(p)$ is the within-group correlation of alarms at level $p$~\cite{noonan2026exceedance}. Neither covers V0, where the score is fitted on the calibration groups. Cross-fitting the score, as in
debiased estimation~\cite{chernozhukov2018dml} and cross-conformal anomaly
detection~\cite{hennhofer2024crossconformal}, is the alternative we compare it with. Adjacent evaluation flaws concern the OOD
set~\cite{bitterwolf2023ninco}, seeds and implementation~\cite{szyc2023uai}, or subgroup
shift~\cite{koch2022hidden,ming2022spurious}. \looseness=-1

\section{Setup}
\label{sec:setup}

\paragraph{Monitors.}
A monitor scores each input; higher means more in-distribution. We use seven post hoc
scores on a classifier with penultimate features $z$ and logits $\ell$. \textbf{Logit
scores} fit nothing: MSP~\cite{hendrycks2017baseline}, Energy~\cite{liu2020energy} and
ELogitNorm, an energy score on $L_2$-normalised logits (normalisation as in LogitNorm~\cite{wei2022logitnorm}; Appendix~\ref{app:scores}). \textbf{Feature scores} fit statistics on a fit set $F$ of training features:
class-conditional Mahalanobis with Ledoit--Wolf shrinkage~\cite{lee2018mahalanobis,ledoit2004lw},
$k$NN (mean cosine distance to the 50 nearest features in $F$; a variant
of~\cite{sun2022knn}) and ViM~\cite{wang2022vim}. ReAct~\cite{sun2021react} fits one
clipping percentile on $F$. A monitor raises an alarm when its score falls below a
threshold $\tau$ set to accept $95\%$ of ID inputs on a calibration set. Definitions are in
Appendix~\ref{app:scores}. \looseness=-1

\paragraph{Groups and thresholds.}
Every image belongs to a group $g$: a slide, patient, lesion, video or case. A threshold is \emph{leaky} (we call it V0) when its calibration images come from groups the scorer was fitted on and the classifier was trained on,
which is what a standard split provides, and \emph{held-out} (V1) when they come from
groups that neither the backbone nor the scorer saw. We use V0 and V1 throughout. We evaluate every threshold on ID
images of further new groups, and report \emph{coverage} (the share accepted; target
$0.95$), the false-alarm rate of each new group, and OOD detection at the threshold. The
target is image-level coverage, the share of a new patient's images that pass; we report
group-weighted coverage beside it. Coverage figures are medians over random group splits and do not guarantee coverage for a single deployment or a single patient. \looseness=-1

\subsection{Two channels of group overlap}
\label{sec:channels}
Write $\AUROC(s;I,O)$ for the AUROC of score $s$ separating ID set $I$ from OOD set $O$.

\paragraph{Scorer channel.}
Hold the backbone fixed. Split the training groups into halves $\mathcal{G}_A,
\mathcal{G}_B$, fit the score on the training images $F_a$ of one half, and compare held-out
ID images from groups the scorer has seen ($I_a$) with those it has not ($I_b$):
\begin{equation}
\Deltafit = \tfrac12\textstyle\sum_{(a,b)\in\{(A,B),(B,A)\}}
\big[\AUROC(s_{F_a};I_a,O)-\AUROC(s_{F_a};I_b,O)\big].
\label{eq:deltafit}
\end{equation}
Both terms use the same fitted score and the same OOD scores, so $\Deltafit$ reflects only
how one scorer ranks seen against unseen groups; swapping the halves balances their
difficulty. Logit scores fit nothing, so $\Deltafit\equiv0$ for them.

\paragraph{Backbone channel.}
Retrain the classifier on a subset $S$ of training groups and compare, within that model,
held-out images of groups in $S$ with images of groups never used:
$\Deltabb=\AUROC(s;I_{\text{seen}},O)-\AUROC(s;I_{\text{unseen}},O)$. For logit scores this
is pure backbone leakage; for feature scores it contains both channels. Because two random
sets of groups also differ, we compare every $\Deltabb$ with a \emph{placebo}: the same
contrast between two random halves of the unseen groups, stratified like the seen/unseen
split, over 100 draws. \looseness=-1

\subsection{Study design and data}
\label{sec:data}
We distinguish three evaluation populations. \emph{Internal, group-disjoint}: new patients,
slides or videos from the same sites and devices as training; most results are of this kind,
because we ask what a split shared with training hides about such patients.
\emph{Additional datasets}: six datasets that no earlier analysis used, three in pathology (MIDOG++,
SICAPv2, BRACS), retinal OCT (OCTDL), colonoscopy (LIMUC) and surgical video (Cholec80), on which the same threshold procedure was applied once, unchanged; none of them was used to choose it. Models are trained on part of each, so this evaluation is internal and group-disjoint, and it does not test other sites or devices. OOD sets come from another site or device only on
Camelyon17 (hospital~2), chest X-ray (Shenzhen) and DermaMNIST (PAD-UFES-20); elsewhere
they are held-out classes from the same source, a near-OOD shift. \emph{Replication}: three published methods~\cite{oh2024pathood,mehta2022skin,narayanaswamy2023know} rerun under
group-level splits. Reference standards are the expert labels released with each dataset
(\tableref{tab:data}); sites and labelling are detailed in Appendix~\ref{app:provenance}. All data are public. The \texttt{crossfit-ood} code is released (\sectionref{sec:intro}); the analysis code and the full result files will be released upon acceptance. \looseness=-1

\tableref{tab:data} lists the eight development datasets and the six additional datasets. Camelyon17 is primary: its WILDS
\texttt{\detokenize{id_val}} split reuses training slides, and hospital~2 is the OOD
set~\cite{bandi2019camelyon17,koh2021wilds}. The 30 ID slides come from three hospitals (10 each).
Scorer-channel fits use half of them (15 slides); threshold analyses hold out 10 slides as new
and keep 20 for development, of which V1 sets 10 aside for calibration; the group-count analysis
adds hospital~1 (40 slides). We use eight ImageNet-initialised CNNs
fine-tuned per task and five frozen foundation models (FMs) with a linear head, on Camelyon17
and, for the threshold and OOD-ladder analyses, on BreakHis:
UNI~\cite{chen2024uni}, Virchow2~\cite{zimmermann2024virchow2},
CONCH~v1.5~\cite{lu2024conch,ding2025titan} and DINOv2-B/L~\cite{oquab2024dinov2}. Any pretraining exposure of an FM to our data would affect seen and unseen patients alike; RAD-DINO~\cite{perezgarcia2025raddino},
used for chest X-rays, was pretrained on NIH ChestX-ray14 (pretraining data of every FM: Appendix~\ref{app:breadth}). For
the backbone channel we retrain three CNNs (ResNet-50, ConvNeXt-T, DenseNet-121; seeds
42--44; two balanced folds) on Camelyon17, BreakHis, brain MRI, ISIC 2019 and capsule
endoscopy, with held-out images of seen groups separated from training images (whole
magnifications on BreakHis; two-frame gaps on video). Published methods are rerun in
\sectionref{sec:res-conclusions}; MIDOG++~\cite{aubreville2023midogpp} is described in
Appendix~\ref{app:provenance}. \looseness=-1

\begin{table}[t]
\centering
\caption{Datasets. Leak rate: share of standard-split ID evaluation images whose group is
in training. $n_{\text{gr.}}$: training groups (per $\Deltafit$ fit: \tableref{tab:breadth}); for
the additional datasets, all ID groups. $^h$Held-out class of the same source. $^k$Also Kvasir-Capsule frames. Reference standards
are the labels released with each dataset, none relabelled (Appendix~\ref{app:provenance}).
Sources: Camelyon17~\cite{koh2021wilds}; BreakHis~\cite{spanhol2016breakhis}; ISIC 2019~\cite{tschandl2018ham,combalia2019bcn}; DermaMNIST~\cite{yang2022medmnist}; Brain MRI~\cite{cheng2015brain}; Capsule~\cite{smedsrud2021kvasir}; NIH CXR14~\cite{wang2017chestxray}; Kermany OCT~\cite{kermany2018oct}; MIDOG++~\cite{aubreville2023midogpp}; SICAPv2~\cite{silvarodriguez2020sicap}; BRACS~\cite{brancati2022bracs}; OCTDL~\cite{kulyabin2024octdl}; LIMUC~\cite{polat2023limuc}; Cholec80~\cite{twinanda2017endonet}.}
\label{tab:data}
\begin{tabular}{@{}lllrll@{}}
\toprule
Dataset & Group & Leak & $n_{\text{gr.}}$ & OOD & Reference standard \\
\midrule
Camelyon17 & slide   & 100\% & 30 & hospital 2 & pathologist regions \\
BreakHis & patient & $\sim$100\% & 56--61 & subtypes$^h$ & biopsy diagnosis \\
ISIC 2019 & lesion & 60.8\% & 11{,}041 & DF, VASC$^h$ & histopath./consensus \\
DermaMNIST & lesion & 34.6\% & 5{,}678 & PAD-UFES-20 & as HAM10000 \\
Brain MRI & patient & 98.8\% & 108 & meningioma$^h$ & released tumour type \\
Capsule & video & 100\% & 27 & angiectasia$^h$ & expert frame labels \\
NIH CXR14 & patient & 82.0\% & 25{,}139 & Shenzhen & report-mined \\
Kermany OCT & patient & 87.9\% & 4{,}267 & drusen$^h$ & expert grading \\
\midrule
\multicolumn{6}{@{}l}{\emph{Additional datasets: our own splits, procedure applied unchanged}} \\
MIDOG++ & case & -- & 298 & lymphoma$^h$ & expert consensus \\
SICAPv2 & patient & -- & 93 & Gleason 5$^h$ & pathologist Gleason \\
BRACS & patient & -- & 138 & FEA, ADH$^h$ & pathologist RoIs \\
OCTDL & patient & -- & 708 & RAO, RVO, VID$^h$ & released diagnosis \\
LIMUC & patient & -- & 556 & Mayo 3$^h$ & Mayo score, gastroent. \\
Cholec80 & video & -- & 80 & packaging$^{h,k}$ & released phase labels \\
\bottomrule
\end{tabular}
\end{table}

\subsection{Statistics}
\label{sec:stats}
Intervals come from a grouped delete-a-block jackknife that refits the whole pipeline on each
deletion~\cite{busing1999jackknife}, because the score is itself fitted on the groups: in a
simulation matched to our splits it reaches $\ge0.93$ coverage in 48 of 49 cells, where a
fixed-score cluster bootstrap falls to $0.75$ (Appendix~\ref{app:coverage}). Metrics are
\emph{pooled} over images, the unit a deployed monitor acts on; we also report them
\emph{group-weighted}, with every group carrying equal total weight. A \emph{cell} is one trained model (architecture, seed, fold) with one score. A model or cell is
\emph{flagged} when its accuracy on new groups is below $0.8$ (on OCTDL, LIMUC and Cholec80 also when balanced accuracy is below $0.6$); otherwise it passes the \emph{accuracy gate} and is \emph{clean}. Further flags, the split into
primary and post hoc analyses, and all analysis choices are in Appendix~\ref{app:stats}. Cells and the 200 random splits are not independent deployment cohorts, since they reuse datasets, groups and training runs; their spread shows sensitivity to model choice, initialisation and partitioning only. \looseness=-1

\section{Results}
\label{sec:results}

\subsection{Coverage of the standard threshold on new patients}
\label{sec:res-threshold}

\begin{figure}[t]
\centering
\includegraphics[width=\linewidth]{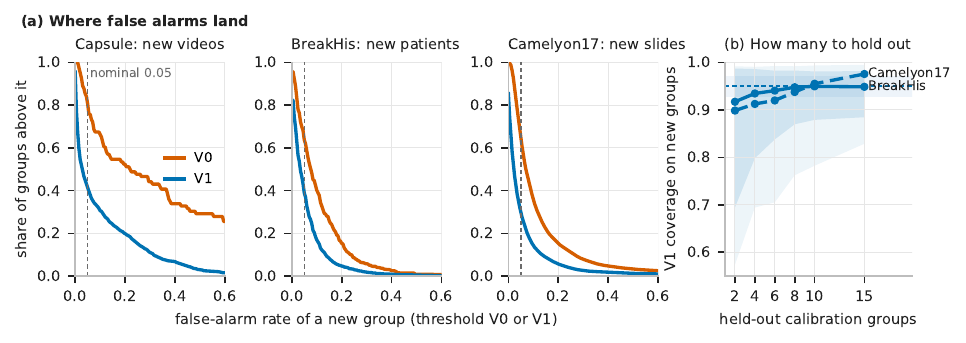}
\caption{(a) Share of new groups whose false-alarm rate exceeds a given value, at the leaky
threshold (V0) and at a threshold set on held-out groups (V1); nominal rate $0.05$ (dashed).
Pooled over models, both scores and 200 random splits of the main threshold analysis. (b) V1 coverage on new groups as
the number of calibration groups grows (Mahalanobis; median over models of the median, line,
and of the 5th--95th percentiles over 200 draws, band); shaded strip: $0.93$--$0.97$.}
\label{fig:alarms}
\end{figure}

A threshold set the standard way (V0) misses its target on new patients (\figureref{fig:hero}). We apply it to ID images
of patients, slides or videos that neither the backbone nor the scorer has seen. Coverage falls short of the nominal $0.95$ for CNNs in every dataset where each group contributes many images, and for FMs except on brain MRI. It is $0.63$ for CNNs on capsule video, $0.88$ for CNNs on BreakHis and $0.81$--$0.93$ across the four Camelyon17 model--score rows ($0.87$--$0.93$ with Mahalanobis; all rows in \tableref{tab:q9rows}). With the median taken over every model and group-partition pair, a monitor validated this way raises 25--30 false alarms per 100
ID capsule frames over five scores, against 5--8 under V1 (37 for CNNs with Mahalanobis), and 10--15 per 100 BreakHis images over seven scores, against 5--6. Alarms cluster within a video, slide or patient
(\figureref{fig:alarms}a). In a retrospective simulation that sends a case for review when more than $10\%$ of its ID images raise an alarm, V0 would send $66\%$ of new capsule videos against $31\%$ under V1 (all datasets and rules in Appendix~\ref{app:cases}). \looseness=-1

 Subgroups that the standard split shows as safe carry many of the excess alarms: hospital-4 tumour patches of new Camelyon17 slides raise alarms at $0.38$ ($k$NN) against $0.02$ on fitted slides (Appendix~\ref{app:subgroups}).

When the seen groups are the harder ones, the error runs the other way: the V0
threshold sits too low, accepts nearly everything and raises too few alarms. On ISIC 2019 the seen lesions are
those with several images, mostly from one source and with more melanoma and basal cell
carcinoma than the single-image lesions that dominate new data; in the rerun of
\citet{mehta2022skin} the V0 threshold covers $0.984$ of new lesions and catches
$3.5$--$8.3\%$ of OOD images, against $0.952$ and $11.5$--$15.9\%$ for a threshold set on
held-out lesions (Appendix~\ref{app:published}). \looseness=-1

\subsection{The two channels measured separately}
\label{sec:res-channels}

The backbone may have been trained on a seen patient, and the scorer has been fitted on that patient's features. We measure each channel separately; the two can interact, so we do not add them.

\paragraph{The scorer channel.}
With the backbone fixed and only the scorer's fit set changed, the scores that fit distance statistics on the features (Mahalanobis, $k$NN, ViM) rank
seen slides above new ones (\tableref{tab:camelyon}). Across eight fine-tuned CNNs,
Mahalanobis AUROC falls from $0.948$ to $0.810$ (median $\Deltafit=+0.127$); with every
slide weighted equally the gap is $+0.070$, and the share of CNNs whose interval excludes
zero rises, because a few large slides inflate both the pooled effect and its variance. Over three
seeds per CNN the median is $+0.102$ ($k$NN $+0.108$; Appendix~\ref{app:scores}).
ReAct, which fits only a percentile, does not move. The channel stays open when the
backbone has never been trained on the task: on five frozen FMs the median feature-score
$\Deltafit$ is $+0.067$ (UNI $+0.049$ to CONCH~v1.5 $+0.097$), positive for every FM averaged
over folds, although single folds can disagree in sign with 15 slides per fit. It
replicates beyond Camelyon17 (\tableref{tab:breadth}): large where groups contribute many
images (capsule $+0.24$, BreakHis $+0.20$), small where they contribute one or two
(DermaMNIST $+0.02$, ISIC 2019 $+0.04$). \looseness=-1

\paragraph{The backbone channel.}
Logit scores fit nothing, so only the backbone can inflate them. We retrain three CNNs on
half of the groups and compare, within each model, held-out images of seen groups with
images of unseen ones (\tableref{tab:backbone}). MSP, a pure backbone-channel measurement, separates from a placebo contrast between two random halves of the unseen groups ($z>2$) on seven of the eight datasets with clean cells (ISIC 2019 and Cholec80 have none), and on five at the Bonferroni level $z>2.5$. It rises by $0.09$ to $0.24$ on BreakHis, Camelyon17, capsule video, SICAPv2 and BRACS ($z$ from $2.4$ to $14.1$); on OCTDL and LIMUC the rise is small ($+0.015$, $+0.024$), and their $z$ reflects a narrow placebo with many patients more than effect size; on brain MRI it does not separate. Many cells are flagged (Camelyon17 9, capsule 13, SICAPv2 12 of 18), but over all cells the MSP medians are similar ($+0.151$, $+0.221$, $+0.146$), and all 18 MSP cells are positive on BreakHis, Camelyon17 and capsule. The channel is not confined to
logit scores: on Camelyon17, ReAct, immune to the scorer channel, rises by $0.17$--$0.26$ on fold 0
(\tableref{tab:retrain-full}), and it survives ensembling (Appendix~\ref{app:retrain}). The count of seven is unchanged when images with a near-duplicate among the training images are removed from both seen and unseen sets (Appendix~\ref{app:retrain}). \looseness=-1

The channel opens as fine-tuning proceeds (\figureref{fig:epochs}; six runs per CNN, three seeds on each of two folds). We added this analysis after the main BreakHis results. With ImageNet weights (epoch 0), only the scorer channel acts, and Mahalanobis V0 covers $0.90$--$0.93$. After 50 epochs it covers $0.81$--$0.92$, lower in all twelve runs: by $0.04$--$0.13$ on fold 0 and by $0.001$--$0.04$ on fold 1. Over the same epochs, accuracy on seen patients rises to $0.98$--$0.99$, while accuracy on new patients stays at $0.82$--$0.94$ from epoch 1 on. V1 stays at about $0.95$ throughout. This fine-tuning effect is specific to BreakHis: on LIMUC and Cholec80, fine-tuning has no consistent effect on V0 (Appendix~\ref{app:external}); there the scorer channel carries the shortfall. \looseness=-1

\begin{figure}[t]
\centering
\includegraphics[width=\linewidth]{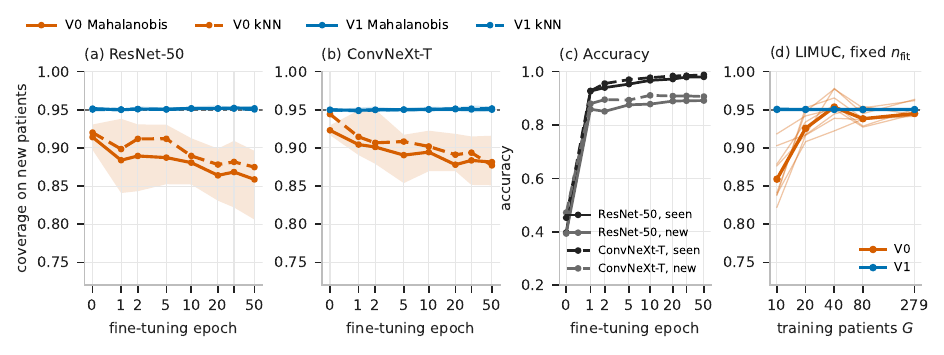}
\caption{Fine-tuning and the number of training patients. (a--c) Fine-tuning opens the backbone channel (BreakHis; seeds 42--44 on two folds). (a, b) Coverage on new
patients of V0 and V1 over fine-tuning epochs (log scale; epoch 0 = ImageNet weights); lines: median over the six runs of
the median over 200 splits; bands: min--max over runs (Mahalanobis). (c) Accuracy on seen and new patients, median over runs.
(d) Fewer training patients open the scorer channel (LIMUC, \sectionref{sec:fix}): scorer fitted on $G$ training patients with the
number of fit images fixed, backbone fixed; thin lines: four models $\times$ two scores, median over three draws of patients; thick: their median.}
\label{fig:epochs}
\end{figure}

\begin{table}[t]
\centering
\caption{Backbone channel: within-model $\Deltabb$ (seen minus unseen groups; median over CNN cells: 3 CNNs $\times$ seeds 42--44 $\times$ 2 folds). Clean: unseen-group accuracy $\geq0.8$; medians are over clean cells where any exist, and over all cells in ``all'' (MSP); Maha: Mahalanobis. $z$: distance of the MSP median from the placebo distribution (all cells), in placebo standard deviations; flagged: every cell flagged. Separates: $z>2$; at $z>2.5$ (Bonferroni, eight one-sided tests) five of eight do; Camelyon17 and OCTDL do not. Seen images are separated from training images by a per-dataset rule (Appendix~\ref{app:retrain}). On ISIC 2019 the classifier is 13 points more accurate on seen lesions. Below the rule: additional datasets.}
\label{tab:backbone}
\begin{tabular}{@{}lcrrrrr@{}}
\toprule
Dataset & Clean & MSP & Maha & $k$NN & $z$ & all \\
\midrule
BreakHis & 18/18 & $+.088$ & $+.131$ & $+.094$ & $2.6$ & $+.088$ \\
Camelyon17 & 9/18 & $+.137$ & $+.079$ & $+.139$ & $2.4$ & $+.151$ \\
Capsule & 5/18 & $+.238$ & $+.345$ & $+.354$ & $4.2$ & $+.221$ \\
Brain MRI & 18/18 & $+.031$ & $+.067$ & $+.027$ & $1.2$ & $+.031$ \\
ISIC 2019 & 0/18 & $+.049$ & $+.064$ & $+.037$ & flagged & $+.049$ \\
\midrule
LIMUC & 18/18 & $+.024$ & $+.027$ & $+.014$ & $6.3$ & $+.024$ \\
Cholec80 & 0/18 & $+.023$ & $+.056$ & $+.048$ & flagged & $+.023$ \\
OCTDL & 18/18 & $+.015$ & $+.045$ & $+.020$ & $2.2$ & $+.015$ \\
BRACS & 18/18 & $+.183$ & $+.191$ & $+.183$ & $14.1$ & $+.183$ \\
SICAPv2 & 6/18 & $+.196$ & $+.196$ & $+.200$ & $6.1$ & $+.146$ \\
\bottomrule
\end{tabular}
\end{table}

\paragraph{Reading the two channels together.}
For a frozen backbone, only the scorer channel acts, and cross-fitting the scorer over
groups addresses it, at the price of a conservative threshold (\sectionref{sec:fix}). For a fine-tuned backbone, both act, and the backbone channel cannot be
removed after training: in \sectionref{sec:fix}, cross-fitting the scorer of a fine-tuned
CNN still leaves its threshold off target ($0.98$--$0.99$ on Camelyon17 and BreakHis). \looseness=-1

\subsection{Consequences for detector comparisons}
\label{sec:res-conclusions}

\paragraph{A published ranking.}
\citet{oh2024pathood} benchmark OOD detectors on BreakHis with a split drawn from ID
images, which places every test patient in training. We reimplemented their protocol (the code is no longer available) and ran it 40 times per split with ViT-B/16 (\tableref{tab:a6}, Appendix~\ref{app:published}). A patient-level split lowers balanced accuracy from $0.81$ to $0.37$ and the AUROC of
every detector, by $0.04$ to $0.14$ (ViM), all intervals above zero. ViM still beats seven of the
eight other detectors, but its margin over Mahalanobis shrinks from $+0.013$
to $+0.003$ $[-0.007,+0.013]$, so the lead behind their recommendation is no longer resolved. Our reimplementation falls short of the published accuracy ($0.81$ vs $0.95$) and every patient-split run is flagged, so this shows how far a split can move such a benchmark and does not show that its conclusion was wrong. \looseness=-1
\paragraph{Which detector to deploy.}
The leaky split favours fitted scores, so choosing a detector on it picks the wrong one
where groups are few and large. On BreakHis, Mahalanobis is the best detector in all 60
scorer-channel cells under the leaky split and in 1 of 60 under the group-disjoint split,
where Energy or ELogitNorm win. Counts for the retrained models and the dermatology reruns, where the effect is small, are in Appendix~\ref{app:detector-extra}. \looseness=-1

\section{Predicting where the effect is large}
\label{sec:mechanism}

The effect ranges from negligible (dermatology) to severe (capsule video). We derive a
first-order model of the scorer channel that explains how its inflation ranks across settings,
and test predictions that use no observed $\Deltafit$; it is not meant to predict the size.

\paragraph{Model.}
Let a feature be $z=\mu+b_g+e$, with a group offset $b_g$ and within-group noise $e$. A
Mahalanobis scorer fitted on $G$ groups estimates a covariance that already contains each
fitted group's offset with weight $1/G$. By the Sherman--Morrison identity, a seen group's
offset is shrunk by the factor $1/(1+u/G)$, where $u$ is the squared Mahalanobis norm of an unseen
group's offset under the fitted precision. The seen-minus-unseen gap in squared distance
is then
\begin{equation}
\Delta M^2\approx\frac{u^2}{G+u},\qquad \Deltafit\approx\Delta M^2\cdot
\mathbb{E}_{I}\!\left[f_O(M^2_I)\right],
\label{eq:model}
\end{equation}
where the second factor is the density of OOD distances at ID distances: the inflation
needs both a seen-group advantage and an OOD set close enough for that advantage to reorder
ID and OOD. All three quantities ($u$, $G$, the overlap density) are measurable on unseen
groups alone. For $k$NN, a seen image finds neighbours from its own group as long as the
bank holds about $k$ images of that group, so its inflation depends on images per group
relative to $k$ and does not depend on $G$. Derivation and a simulation check are in Appendix~\ref{app:model}.

\paragraph{The model ranks settings.}
Across 129 Mahalanobis cells of three datasets (BreakHis, Camelyon17, DermaMNIST), predicted and observed $\Deltafit$ correlate
at Spearman $\rho=0.93$. A stronger test uses new OOD sets. We built an OOD ladder from near
to far for Camelyon17 and BreakHis (held-out hospital or subtypes, another tissue, dermoscopy,
natural images) on 13 backbones each and computed the model's predictions from $u$, $G$ and
the overlap density alone, with no parameter fitted to observed $\Deltafit$. In all 156 comparisons of two rungs within the same
backbone, the observed order matched the predicted one (no inversion;
$\rho=0.98$ on Camelyon17, $0.99$ on BreakHis). The model is a ranking tool: it underestimates the size of the gap, and more fit groups shrink but do not close it (caveats and the number of fit groups in Appendix~\ref{app:model-extra}). \looseness=-1

\section{Fixing the threshold}
\label{sec:fix}

\paragraph{Procedure.}
Hold out a set $C$ of groups that neither the backbone nor the scorer sees, fit the scorer
on the remaining groups, and set $\tau$ at the 5th percentile of ID scores on $C$ (V1). Of six candidate rules, V1 came closest to $0.95$ across 42 cells
and 200 splits (median $|$coverage$-0.95|$ $0.003$; next best $0.007$; Appendix~\ref{app:pac}). Images of one patient are
correlated, so V1 has no finite-sample guarantee at our group counts (Appendix~\ref{app:pac}). \looseness=-1

V1 brings the median coverage on new groups, over 200 calibration draws, of each of the 16 dataset $\times$ backbone-family $\times$ score rows to $0.944$--$0.960$. This includes capsule CNNs, whose V0 coverage was $0.63$ for Mahalanobis and $0.62$ for $k$NN (\figureref{fig:hero}; all rows in \tableref{tab:q9rows}). The V0--V1 difference combines both channels with the smaller fit set that V1 leaves (\tableref{tab:estimands}), so it does not estimate either channel alone. With every video weighted equally, capsule V1 coverage averages $0.91$, below target (\figureref{fig:hero}, right column). V1 corrects errors in both directions; where V0 raised too few alarms it lowers coverage ($0.984\to0.952$ in the ISIC rerun). V0's higher detection mostly reflects its lower coverage (Appendix~\ref{app:fix-extra}). The threshold does not improve separation: at V1 the detectors catch only $1.5$--$9\%$ of BRACS atypia tiles and $0.2$--$29\%$ of SICAPv2 Gleason~5 patches. \looseness=-1

\paragraph{Cost.} Withholding 4 to 12 training groups changes accuracy on new BreakHis patients by $-0.02$ to $+0.01$ but lowers it by up to $0.09$ on Camelyon17, which has 30 slides.

\paragraph{Additional datasets.}
We applied the procedure unchanged to six datasets that no other analysis touched: three in pathology, with the same four backbones, and three outside it (Appendix~\ref{app:provenance}). BRACS has 142 breast patients (138 with ID tiles). For the three unflagged models (all but DINOv2-B), coverage moves from $0.83$--$0.88$ under V0 to $0.95$ under V1, with a $5$th--$95$th percentile over splits of $0.92$--$0.97$ (\figureref{fig:hero}). Over seeds 42--44, both fine-tuned CNNs pass the accuracy gate in all six runs (V0 $0.84$--$0.89$, V1 $0.95$; Mahalanobis and $k$NN). With patients weighted equally, V1 coverage stays below target, as for capsule video (Appendix~\ref{app:external}). \looseness=-1

On two of the three datasets outside pathology, V0 was already close to target. On OCTDL retinal OCT~\cite{kulyabin2024octdl}, with $2.6$ images per patient, it covers $0.92$--$0.93$ for two fine-tuned CNNs (Mahalanobis). On LIMUC colonoscopy~\cite{polat2023limuc}, with about 19 images per patient but 279 training patients, it covers $0.93$--$0.96$ for four models ($0.94$--$0.96$ for DenseNet-121 over three seeds). V1 gives $0.95$ on both (\figureref{fig:hero-side}). Fitting the scorer on fewer patients brings the shortfall back (\figureref{fig:epochs}d): with the backbone fixed and 100--190 fit images, V0 covers $0.94$--$0.96$ with 279 training patients but $0.86$ with 10 (median over four models and two scores; $0.82$--$0.92$ for each), while V1 stays at $0.95$. \looseness=-1

Cholec80 surgical video~\cite{twinanda2017endonet} has the opposite profile: 40 training videos, each with a few hundred frames. Fine-tuned DINOv2-B passes the accuracy gate in four of five seeds; for it, V0 covers $0.86$--$0.89$ (Mahalanobis and $k$NN) and V1 $0.95$, with a $5$th--$95$th percentile over splits of $0.93$--$0.96$ and $0.94$--$0.95$ with every video weighted equally (\figureref{fig:hero}). The share of new videos with more than $10\%$ false alarms falls from $0.48$--$0.68$ to $0.05$--$0.10$. ResNet-50, ConvNeXt-T and frozen DINOv2-B are flagged and follow the same pattern (frozen DINOv2-B: V0 $0.87$--$0.88$).
On SICAPv2 every threshold model is flagged (\tableref{tab:backbone} uses separately retrained CNNs), and on MIDOG++ V0 was already near target; all six datasets and their near-OOD detection are in Appendix~\ref{app:external}. \looseness=-1

\paragraph{Thresholds with a group-level guarantee.}
Hierarchical conformal prediction~\cite{lee2026hierarchical} and repeated
subsampling~\cite{dunn2022hierarchical} guarantee group-weighted coverage in finite samples, but at $\alpha=0.05$ they cannot set a threshold below 19 calibration groups. Where they can, they give up most of the detection (Appendix~\ref{app:fix-extra}). \looseness=-1

\paragraph{Cross-fitting the scorer.}
Cross-fitting the scorer over groups~\cite{hennhofer2024crossconformal} keeps all ID data and is a
usable fallback for frozen FMs (coverage $0.95$--$0.98$). For fine-tuned CNNs it is off target
($0.98$--$0.99$ on Camelyon17 and BreakHis; $0.92$ for capsule $k$NN). The error changes sign between datasets, so besides the backbone, smaller fold fits and score-scale differences between folds may contribute. \looseness=-1

A median near $0.95$ does not mean that one calibration reaches that level for each hospital or
patient: the 5th percentile over draws is $0.61$ for Camelyon17 CNNs and $0.75$ for capsule CNNs
(Mahalanobis; \tableref{tab:q9rows}, \figureref{fig:alarms}b).
With one scorer for all splits, the design effect (\sectionref{sec:related}), computed from the within-group correlation of alarms on unseen groups, predicts this spread to within a factor of about 1.5 (ratio of observed to predicted standard deviation $0.65$--$1.46$ per model, median per row). It is a lower bound when the scorer is refitted per split ($2.1$--$2.8$ in three of four Camelyon17 rows; Appendix~\ref{app:rhoI}).
With 2 to 15 calibration groups, no rule we tried keeps $95\%$ of single calibrations within $\pm0.02$ of $0.95$. A bootstrap over groups (V1-PAC) lifts the tail at a further cost in
detection (Appendix~\ref{app:pac}). V1 also does not protect every subgroup: hospital-4 tumour patches
of new Camelyon17 slides are still flagged at $0.07$--$0.14$ (\tableref{tab:subgroups}). \looseness=-1

\medskip
\noindent\fbox{\begin{minipage}{\dimexpr\linewidth-2\fboxsep-2\fboxrule\relax}
\textbf{Practical rule.}
\begin{itemize}[leftmargin=*,itemsep=0pt,topsep=2pt]
\item Before training, set aside patients that neither the model nor the monitor will see, and set the threshold on them. Hold out as many as the cohort allows; about ten groups expose large leakage effects but do not give a stable threshold (\tableref{tab:flow}).
\item With few, image-rich groups one draw can fall short ($5$th percentile $0.88$ for 15 BreakHis patients, \figureref{fig:alarms}b); repeat it and report the spread and the worst patient and subgroup.
\item Estimate the within-group correlation of alarms on the held-out groups; the design effect then predicts the spread, too low if the scorer is refitted per split (Appendix~\ref{app:rhoI}).
\item If no patients can be spared and the backbone is frozen, cross-fit the scorer over patients and expect a conservative threshold; this does not repair a fine-tuned backbone.
\end{itemize}
\end{minipage}}

\section{Discussion}
\label{sec:discussion}

In practice the threshold error matters more than the shift in AUROC. On Camelyon17, the scorer channel moves the AUROC by only $0.07$--$0.13$, yet the Mahalanobis threshold built on the same split accepts only $87$--$93\%$ of ID patches from new slides (CNNs and FMs). False alarms also concentrate on single patients and subgroups (\figureref{fig:alarms}a). With a simulated $10\%$ case-review rule, V0 would send $66\%$ of new capsule videos to review against $31\%$ under V1 (\sectionref{sec:res-threshold}). The risk is highest where groups are few and
image-rich, as in whole-slide pathology and endoscopy video, and lowest with one image per patient.

\paragraph{Benchmarks.}
Standard benchmark splits share groups (Appendix~\ref{app:audit}). In our single-coder audit, 13 of 24 papers leave the split unit unclear for at least one dataset and 2 split by image; this concerns reporting and does not show leakage (Appendix~\ref{app:survey}). Other benchmarks already split by group: BedBench cross-validates its probes grouped by object~\cite{bedbench}, and S-Chain keeps each patient in either train or test~\cite{schain}. A monitor's threshold needs the same care.

\paragraph{Limitations.}
Pooled effects are larger than group-weighted ones; on Camelyon17 the scorer channel roughly halves when slides are weighted equally, though no conclusion changes sign. Effects are small in dermatology, and on chest X-rays only one cell (RAD-DINO $k$NN, $+0.089$) is interpretable, because RAD-DINO's pretraining included these images. The backbone channel separates from a placebo on seven of the eight datasets with clean cells (five at the Bonferroni level), and not on brain MRI (ISIC 2019 and Cholec80 have none), also after near-duplicates of training images are removed; it is small on OCTDL and LIMUC and rests partly on flagged cells (\tableref{tab:backbone}), although all-cell medians agree. Surviving the placebo is consistent with a backbone leakage channel but does not establish causation. Our rerun of Oh et al.\ falls below the published numbers, so we compare splits within it. The first-order model underestimates magnitude ($1.1\times$ on DermaMNIST up to $6.5\times$ on Camelyon17, up to $8.3\times$ on LIMUC and $9\times$ on Cholec80; it overestimates one LIMUC cell, fine-tuned DINOv2-B), and its test covers one OOD ladder per dataset. We study image-level classification monitors on public, retrospective data; segmentation, 3D and prospective deployment are outside our scope. Results come from fourteen public ID datasets (eight development, six additional) and may not transfer unchanged to other modalities, institutions or prevalence regimes.

\section{Conclusion}
\label{sec:conclusion}
A threshold calibrated on patients that the model or its score has seen misstates the false-alarm rate on new patients. The score's own fit does this even on a frozen backbone, and fine-tuning adds a backbone effect that survives a placebo. Calibrating on unseen patients brings the median to $94$--$96\%$, but single calibrations still miss, most where groups are few and image-rich. When one score serves all splits, the within-patient correlation of alarms predicts the typical spread to within a factor of about 1.5. Deploying teams should set the threshold on patients that neither the model nor the score has seen, repeat the calibration draw, and report the spread and the worst patient. Without these steps, a monitor validated at a $5\%$ false-alarm rate can raise alarms on about $37\%$ of the frames of a new capsule video.

\clearpage

\bibliography{refs_base,refs_addendum,refs_r5r7,refs_khai}

\appendix

\section{Guide to the appendices}
\label{app:guide}
Each row names a claim of the main text and the appendix that gives its details; numbers are given only in the main text and in the appendix itself.

\begin{center}
\begin{tabular}{@{}>{\raggedright\arraybackslash}p{0.66\linewidth}p{0.28\linewidth}@{}}
\toprule
Claim & Details \\
\midrule
A $95\%$ threshold set on the standard split misses its target on new patients & \ref{app:scores}, \ref{app:breadth}, \ref{app:threshold-extra} \\
False alarms concentrate on single patients and hidden subgroups & \ref{app:weighting}, \ref{app:cases} \\
The scorer channel, including with frozen foundation models & \ref{app:scores}, \ref{app:coverage} \\
The backbone channel, tested against a placebo & \ref{app:retrain} \\
Doses: fine-tuning epochs and the number of training patients & \ref{app:model-extra}, \ref{app:external} \\
The first-order model ranks cells but does not size the effect & \ref{app:model}, \ref{app:model-extra} \\
Remedies that do not work, and a predictor that fails & \ref{app:remedies} \\
Held-out calibration (V1): variants, spread over calibration draws, cost & \ref{app:pac}, \ref{app:rhoI}, \ref{app:fix-extra} \\
Additional datasets (BRACS, SICAPv2, MIDOG++, OCTDL, LIMUC, Cholec80) & \ref{app:external}, \ref{app:provenance} \\
Thresholds with a group-level guarantee (HCP, CDF pooling, subsampling) & \ref{app:fix-extra} \\
Detector comparisons and published methods under patient-level splits & \ref{app:ranking}, \ref{app:published} \\
Standard benchmark splits share groups; literature survey & \ref{app:audit}, \ref{app:survey} \\
Data sources, licences and reference standards & \ref{app:provenance} \\
Analysis decisions, what each comparison measures, statistics & \ref{app:prereg}, \ref{app:estimands}, \ref{app:stats} \\
\bottomrule
\end{tabular}
\end{center}

\section{Score definitions and per-backbone results}
\label{app:scores}

Let $z\in\mathbb{R}^d$ be penultimate features, $\ell\in\mathbb{R}^C$ logits, and $F$
the fit set (training features of the groups the scorer may see). All scores are
oriented so that higher means more in-distribution.

\paragraph{Logit family (no fit set).}
\begin{align*}
s_{\text{MSP}}(x) &= \max_c\,\mathrm{softmax}(\ell)_c, \\
s_{\text{Energy}}(x) &= T\log\textstyle\sum_c \exp(\ell_c/T),\quad T=1, \\
s_{\text{ELogitNorm}}(x) &= \log\textstyle\sum_c \exp\big(\ell_c/\lVert\ell\rVert_2\big).
\end{align*}

\paragraph{Feature family (fitted on $F$).}
\emph{Mahalanobis}: with class means $\hat\mu_c$ and a pooled covariance $\hat\Sigma$
estimated on $F$ with Ledoit--Wolf shrinkage~\cite{ledoit2004lw} in float64,
$s_{\text{Maha}}(x)=-\min_c (z-\hat\mu_c)^\top\hat\Sigma^{-1}(z-\hat\mu_c)$.
Float64 matters: recomputing all eight CNNs in float64 changed the ResNet-50
Mahalanobis $\Deltafit$ by $0.0067$ and every other backbone by at most $0.0011$.
\emph{$k$NN} (a variant of deep $k$NN~\cite{sun2022knn}):
$s_{k\text{NN}}(x)=-\frac1k\sum_{j=1}^{k}\big(1-\bar z^\top\bar z_{(j)}\big)$, the negative
mean cosine distance from the $\ell_2$-normalised feature to its $k=50$ nearest
neighbours in $F$. Sun \etal\ use the distance to the $k$-th neighbour only.
\emph{ViM}~\cite{wang2022vim}: the principal subspace $P$ and the scaling constant $\alpha$ are
fitted on $F$. In the main tables $P$ has the dimension of the reference implementation
($1000$ for $d\ge2048$, $512$ for $d\ge768$, else $d/2$); our earlier runs used $D=d-C$,
which leaves only $C$ residual directions. ViM is well-defined only if the fit has more
images and a higher covariance rank than $D$; with $D=d-C$ four Table~\ref{tab:camelyon}
CNNs fail this (35--745 zero-variance dimensions) and their ViM depends on the number of
BLAS threads, so it is not reported; with the reference dimension all eight are
well-defined and thread-invariant (within $4\times10^{-7}$). Ill-defined cells elsewhere are
flagged and left out of medians. With the frozen
classifier head providing the logits,
$s_{\text{ViM}}(x)=\log\sum_c e^{\ell_c}-\alpha\lVert (I-PP^\top)(z-o)\rVert_2$, where $o$
is the head's origin offset.

\paragraph{ReAct.}
Activations are clipped at the $p$-th percentile of $F$ ($p=90$, one global value) and the
Energy score is computed on the clipped features~\cite{sun2021react}. Its only fitted
quantity is this threshold.

\paragraph{Backbones.}
CNNs: ResNet-18 and -50, DenseNet-121, ConvNeXt-T, MobileNetV3-Large, RegNetY-3.2GF, EfficientNet-B3 and EfficientNetV2-S, ImageNet-initialised and fine-tuned per task. FMs: UNI, Virchow2, CONCH~v1.5,
DINOv2-B/14, DINOv2-L/14, frozen, with a linear head trained on the task for logits.

\begin{table}[h]
\centering
\caption{Scorer channel on Camelyon17 (8 fine-tuned CNNs, seed 42; 15 slides per fit).
AUROC with the scorer fitted on the evaluation slides (same) or on disjoint slides, and
$\Deltafit$ (Eq.~\ref{eq:deltafit}), median and range over CNNs, pooled over patches and
with every slide weighted equally. CI$>0$: CNNs whose jackknife interval excludes 0
(pooled / slide-weighted). ViM uses the subspace dimension of~\cite{wang2022vim}; with
$D=d-C$ its fit is ill-defined for four CNNs (Appendix~\ref{app:scores}). Logit scores fit
nothing ($\Deltafit\equiv0$).}
\label{tab:camelyon}
\begin{tabular}{@{}lcccccc@{}}
\toprule
 & & & $\Deltafit$ & & $\Deltafit$ & \\
Score & Same & Disjoint & pooled & Range & slide-wt. & CI$>0$ \\
\midrule
Mahalanobis & 0.948 & 0.810 & $+0.127$ & $+0.059$ to $+0.216$ & $+0.070$ & 2 / 4 of 8 \\
$k$NN       & 0.925 & 0.813 & $+0.108$ & $+0.054$ to $+0.203$ & $+0.067$ & 7 / 8 of 8 \\
ViM         & 0.944 & 0.833 & $+0.095$ & $+0.044$ to $+0.120$ & $+0.049$ & 1 / 2 of 8 \\
ReAct       & 0.781 & 0.780 & $+0.001$ & $-0.001$ to $+0.005$ & $0.000$ & 0 / 0 of 8 \\
\bottomrule
\end{tabular}
\end{table}

\paragraph{Seed sensitivity.}
\tableref{tab:camelyon} shows seed 42. \tableref{tab:seeds} adds seeds 43 and 44 for all eight
CNNs (same pipeline; seed 42 reproduces \tableref{tab:camelyon} to within $10^{-7}$). Seed 42 is the
largest of the three seeds for two CNNs, including ResNet-50, whose seed 42 is the largest cell. Over three seeds, the
median of the per-CNN medians is $+0.102$ for Mahalanobis (range $+0.060$ to $+0.168$), $+0.108$
for $k$NN (range $+0.071$ to $+0.179$; the same value as the seed-42 median, because for the two middle CNNs, DenseNet-121 and RegNetY-3.2GF, seed 42 is also the three-seed median), and $+0.057$ for Mahalanobis with every slide weighted equally; the pooled
Mahalanobis interval excludes zero for 4 of 8 CNNs in at least one seed, and seed 44 is the
weakest.

\begin{table}[h]
\centering
\caption{Camelyon17 scorer channel, Mahalanobis $\Deltafit$ (pooled) per CNN and seed, and the
three-seed median.}
\label{tab:seeds}
\begin{tabular}{@{}lcccc@{}}
\toprule
CNN & Seed 42 & Seed 43 & Seed 44 & Median \\
\midrule
ResNet-18 & $+0.168$ & $+0.217$ & $+0.106$ & $+0.168$ \\
ResNet-50 & $+0.216$ & $+0.078$ & $+0.070$ & $+0.078$ \\
DenseNet-121 & $+0.113$ & $+0.133$ & $+0.061$ & $+0.113$ \\
ConvNeXt-T & $+0.059$ & $+0.063$ & $+0.060$ & $+0.060$ \\
MobileNetV3-L & $+0.099$ & $+0.091$ & $+0.078$ & $+0.091$ \\
RegNetY-3.2GF & $+0.149$ & $+0.160$ & $+0.101$ & $+0.149$ \\
EfficientNet-B3 & $+0.140$ & $+0.200$ & $+0.072$ & $+0.140$ \\
EfficientNetV2-S & $+0.083$ & $+0.093$ & $+0.068$ & $+0.083$ \\
\bottomrule
\end{tabular}
\end{table}

\section{Coverage of the interval methods}
\label{app:coverage}

\paragraph{Design.}
We simulate Gaussian features with a per-group random offset and estimate the coverage of
95\% intervals for $\Deltafit$ under the two-fold protocol of Eq.~\ref{eq:deltafit}. Each
design copies a real split: number of training groups, per-group training sizes, ID
evaluation and OOD sizes (Camelyon17, BreakHis, DermaMNIST, ISIC 2019, Kermany OCT). For
every design and scorer we use five effect levels, from no leakage to $\Deltafit\approx0.15$,
with 100 datasets per cell and the true $\Deltafit$ estimated from independent replicates.
Two interval methods are compared. The first is a cluster bootstrap that resamples groups
with the fitted scores held fixed. The second is a grouped delete-a-block jackknife that
refits the whole pipeline on every deletion~\cite{busing1999jackknife}.

\paragraph{Results.}
At $d=128$, the jackknife reaches coverage $\ge0.93$ in 48 of 49 cells. The exception is
Camelyon17 $k$NN at $\Deltafit\approx0.14$, with $0.92\pm0.03$ (Monte Carlo s.e.). The
bootstrap falls as low as $0.75$, because it ignores refitting variance. At the real
feature dimensions ($d=768$ and $2560$, Camelyon17 design), the jackknife covers in all
20 cells (minimum $0.93$). Power depends on the number of groups: at $\Deltafit\approx0.03$
the jackknife lower bound exceeds 0 in $90$--$100\%$ of datasets for every design, but with
30 slides the real Camelyon17 intervals are wide. For BreakHis and Camelyon17, some real
cells have $\Deltafit$ above the largest simulated value (up to $0.14$), where coverage was
not verified. Fixed-score bootstrap intervals were computed beside the jackknife. ViM is not covered because its estimates are numerically unstable.

\paragraph{Where $\Deltafit$ comes from.}
In all 28 backbone--scorer--fold cases the OOD scores in the two terms of
Eq.~\ref{eq:deltafit} are identical (maximum absolute difference 0), so $\Deltafit$ arises
entirely on the ID side. The median ID-seen score exceeds the median ID-unseen score in 27
of 28 cases, by $-0.10$ to $+0.85$ ID-unseen interquartile ranges.
The folds can disagree: for DINOv2-B, fold 0 gives $-0.07$ and fold 1 $+0.21$.

\paragraph{Threshold calibration per backbone and per slide.}
\tableref{tab:thr-full} gives an earlier Camelyon17 analysis with seven backbones, seed 42
and 20 partitions, reported for its per-backbone and per-slide detail; the primary coverage
estimates use 13 backbones and 200 splits (\figureref{fig:hero};
Appendix~\ref{app:weighting} reconciles the two). Individual backbones spread widely around
the row medians of \sectionref{sec:fix}: the leaky threshold covers $0.57$ (ResNet-50,
Mahalanobis) to $0.95$ (DINOv2), and the disjoint one $0.88$ (ResNet-50) to $0.99$. Where
the leaky threshold is already near target (DINOv2-B/L), the disjoint one changes little.

\begin{table}[h]
\centering
\caption{Camelyon17, 10 new slides, median over 20 partitions (seed 42). Cov.: patch-level
coverage, median [min, max]; $>$10\%: share of new slides with more than $10\%$ false alarms;
worst: false-alarm rate of the worst new slide. CONCH: CONCH~v1.5.}
\label{tab:thr-full}
\begin{tabular}{@{}lcccccc@{}}
\toprule
& \multicolumn{3}{c}{Leaky threshold (V0)} & \multicolumn{3}{c}{Disjoint threshold (V1)} \\
\cmidrule(lr){2-4}\cmidrule(lr){5-7}
Backbone, score & Cov. & $>$10\% & worst & Cov. & $>$10\% & worst \\
\midrule
UNI, Maha & 0.714 [0.36,0.91] & 60\% & 0.88 & 0.973 [0.54,1.00] & 10\% & 0.15 \\
UNI, $k$NN & 0.577 [0.28,0.90] & 70\% & 0.93 & 0.989 [0.46,1.00] & 0\% & 0.05 \\
Virchow2, Maha & 0.832 [0.53,0.94] & 40\% & 0.45 & 0.960 [0.84,0.99] & 10\% & 0.16 \\
Virchow2, $k$NN & 0.798 [0.45,0.94] & 50\% & 0.70 & 0.976 [0.63,0.99] & 10\% & 0.15 \\
DINOv2-B, Maha & 0.948 [0.90,0.98] & 20\% & 0.18 & 0.954 [0.87,0.98] & 20\% & 0.20 \\
DINOv2-B, $k$NN & 0.948 [0.90,0.98] & 20\% & 0.18 & 0.951 [0.87,0.98] & 20\% & 0.18 \\
DINOv2-L, Maha & 0.950 [0.89,0.98] & 20\% & 0.14 & 0.953 [0.86,0.98] & 20\% & 0.20 \\
DINOv2-L, $k$NN & 0.951 [0.89,0.98] & 20\% & 0.16 & 0.956 [0.86,0.98] & 25\% & 0.19 \\
CONCH, Maha & 0.928 [0.88,0.96] & 20\% & 0.17 & 0.956 [0.91,0.98] & 10\% & 0.13 \\
CONCH, $k$NN & 0.780 [0.45,0.93] & 50\% & 0.57 & 0.982 [0.59,1.00] & 0\% & 0.05 \\
ResNet-50, Maha & 0.566 [0.26,0.97] & 30\% & 0.80 & 0.880 [0.52,1.00] & 10\% & 0.24 \\
ResNet-50, $k$NN & 0.702 [0.33,0.96] & 25\% & 0.55 & 0.887 [0.54,1.00] & 10\% & 0.22 \\
ConvNeXt-T, Maha & 0.899 [0.77,0.94] & 40\% & 0.21 & 0.949 [0.84,1.00] & 0\% & 0.08 \\
ConvNeXt-T, $k$NN & 0.876 [0.85,0.93] & 50\% & 0.21 & 0.948 [0.89,0.99] & 0\% & 0.09 \\
\bottomrule
\end{tabular}
\end{table}

\paragraph{Fold count for cross-fitting.}
For frozen FMs, the gap between leaky and cross-fitted AUROC depends little on the number of
folds once each fit holds about 27 slides (\tableref{tab:folds}); this exploratory check
supports cross-fitting as the fallback of \sectionref{sec:fix} for frozen backbones.
\begin{table}[h]
\centering
\caption{Frozen FMs on Camelyon17: leaky AUROC minus cross-fitted AUROC as the number of
folds $K$ grows (slides per fit: 15, 27, 29). The gap shrinks from $K=2$ to $K=10$ and is
stable to leave-one-slide-out ($K=30$, changes $\le0.006$); it is not monotone and so cannot
serve as a bound; we report it as drift with fit size. For the 8 CNNs the gap is $+0.05$ to
$+0.26$ at $K=2$ and $+0.06$ to $+0.17$ at $K=30$. Exploratory; per-fit pooling.
$^c$At ceiling (AUROC $>0.98$ under both variants).}
\label{tab:folds}
\begin{tabular}{@{}lcccccc@{}}
\toprule
& \multicolumn{3}{c}{Mahalanobis} & \multicolumn{3}{c}{$k$NN} \\
\cmidrule(lr){2-4}\cmidrule(lr){5-7}
FM & $K{=}2$ & $K{=}10$ & $K{=}30$ & $K{=}2$ & $K{=}10$ & $K{=}30$ \\
\midrule
UNI       & $+0.004^c$ & $+0.004^c$ & $+0.005^c$ & $+0.142$ & $+0.093$ & $+0.094$ \\
Virchow2  & $+0.021$ & $+0.022$ & $+0.024$ & $+0.135$ & $+0.121$ & $+0.123$ \\
DINOv2-B  & $+0.076$ & $+0.055$ & $+0.058$ & $+0.138$ & $+0.097$ & $+0.098$ \\
DINOv2-L  & $+0.075$ & $+0.057$ & $+0.060$ & $+0.131$ & $+0.099$ & $+0.100$ \\
CONCH~v1.5& $+0.096$ & $+0.085$ & $+0.090$ & $+0.187$ & $+0.158$ & $+0.161$ \\
\bottomrule
\end{tabular}
\end{table}

\section{Backbone channel: retrained models}
\label{app:retrain}

The backbone channel uses ResNet-50, ConvNeXt-T and DenseNet-121, seeds 42--44, two balanced
group-disjoint folds per dataset, retrained with a checkpoint rule that never looks at
held-out images of seen groups (an earlier run that did changed the Camelyon17 medians by at
most $0.017$). Seen images are separated from training images by a per-dataset rule: whole magnifications on BreakHis and two-frame gaps on capsule video. For the four datasets added later, seen images are whole held-out RoIs of training-half patients on BRACS, whole held-out slides on SICAPv2, held-out phase blocks of training-half videos separated from training frames by 60\,s gaps on Cholec80, and on OCTDL held-out images of training-half patients: OCTDL records no visit and, for most images, no eye, so seen images can come from the same eye and visit as training images. The placebo is stratified by patient class on BRACS, by patient Gleason grade on SICAPv2, by majority surgical phase of the video on Cholec80 and by patient diagnosis on OCTDL. Per-cell MSP $\Deltabb$ ranges from $+0.117$ to $+0.224$ on BRACS (18 of 18 positive), $-0.078$ to $+0.232$ on SICAPv2 (16 of 18), $-0.020$ to $+0.085$ on Cholec80 (13 of 18) and $-0.030$ to $+0.052$ on OCTDL (11 of 18). \tableref{tab:retrain-full} gives the Camelyon17 cells. Every MSP $\Deltabb$ cell is
positive on BreakHis ($+0.043$ to $+0.115$), Camelyon17 ($+0.113$ to $+0.265$) and capsule
($+0.101$ to $+0.270$), 18 of 18 each; per-cell values are in the analysis repository (\sectionref{sec:data}). Fold 1 fails the
accuracy gate (unseen-slide accuracy $0.65$--$0.72$) and is flagged. Every $\Deltabb$ is
compared with a placebo: 100 random halvings of the unseen groups, stratified like the
seen/unseen split (hospital, subtype, class or majority class). A first, unstratified placebo
was offset by the uneven hospital mix of its halves ($+0.06$ to $+0.14$ on Camelyon17); the
stratified one is centred at $0.01$. The jackknife standard error of the placebo statistic
matches its spread over draws (ratio $0.72$--$1.05$). On capsule video, fold 1 lacks two
classes in training; restricting to classes present in training changes little. A deep
ensemble of the three seeds keeps the gap for output-based scores (MSP $+0.17$, mutual
information $+0.16$; 6 of 6 intervals above zero) and reduces it for Mahalanobis on averaged
features ($+0.05$). Fine-tuning the last four blocks of UNI or DINOv2-B did not measurably add
to the frozen backbones' gap (placebo $z$ $0.7$--$1.3$; one DINOv2-B fold rose by $0.20$ with all
three seeds). On ISIC 2019, 144 (fold 0) and 115 (fold 1) lesions have all their images in the seen or selection set and none in training; this differs from the LIMUC issue below and does not affect the conclusions, since ISIC 2019 is excluded from the count; excluding these lesions gives MSP $\Deltabb$ $+0.051$ ($+0.049$ before), still with no clean cell.

\paragraph{Near-duplicates.} We remove from the seen and unseen sets every image whose nearest training image of its model's training half, in frozen ImageNet ResNet-50 features, has cosine similarity above $\tau$, the 99.9th percentile of nearest-neighbour similarity between training images of different groups (on OCTDL computed after removing exact copies, see Appendix~\ref{app:external}). This removes a median of 0.1--12\% of seen images per dataset, most on capsule video from adjacent frames, and leaves seven datasets that separate (Table~\ref{tab:neardup}). An earlier filter in each model's own fine-tuned features removed the seen images that the backbone found most familiar, which is the quantity $\Deltabb$ measures: it removed 86\% of seen Camelyon17 patches, reversed the sign there, and left five datasets (Table~\ref{tab:neardup}).

\begin{table}[tbp]
\centering
\caption{Near-duplicate sensitivity. MSP $\Deltabb$ is the all-cell median; $z$ is its distance from the placebo distribution, in placebo standard deviations. Both are shown before and after filtering. Removed images are percentages, median [min, max]. Old: cosine $>0.98$ in each cell's own features, seen only. New: frozen ImageNet ResNet-50 features, fold-matched training images, symmetric filtering. Only datasets with clean cells enter the count: original 7, old 5, new 7. MSP $\Deltabb$ and $z$ before and after filtering: \tableref{tab:neardup-b}.}\label{tab:neardup}
\begin{tabular}{llccc}
\toprule
 & & & Seen & Unseen \\
Dataset & Rule & $\tau$ & removed (\%) & removed (\%) \\
\midrule
BreakHis & old & 0.98 & 5.1\% [0.4, 20.8] & 0.0\% [0.0, 0.0] \\
 & new & 0.9528 & 4.1\% [1.7, 6.4] & 0.0\% [0.0, 0.0] \\
\addlinespace
capsule & old & 0.98 & 4.7\% [0.4, 33.2] & 0.0\% [0.0, 0.0] \\
 & new & 0.9315 & 11.8\% [7.4, 16.2] & 0.1\% [0.1, 0.2] \\
\addlinespace
brain MRI & old & 0.98 & 0.0\% [0.0, 17.9] & 0.0\% [0.0, 0.0] \\
 & new & 0.9454 & 4.6\% [4.3, 5.0] & 0.9\% [0.8, 1.1] \\
\addlinespace
ISIC$^\dagger$ & old & 0.98 & 3.1\% [0.7, 13.2] & 0.0\% [0.0, 0.0] \\
 & new & 0.9747 & 5.0\% [4.8, 5.1] & 0.2\% [0.2, 0.2] \\
\addlinespace
Camelyon17 & old & 0.98 & 86.2\% [29.8, 99.1] & 0.0\% [0.0, 0.0] \\
 & new & 0.9856 & 0.2\% [0.2, 0.3] & 0.2\% [0.2, 0.3] \\
\addlinespace
Cholec80$^\dagger$ & old & 0.98 & 0.0\% [0.0, 1.2] & 0.0\% [0.0, 0.0] \\
 & new & 0.9300 & 1.2\% [0.3, 2.0] & 0.1\% [0.1, 0.1] \\
\addlinespace
BRACS & old & 0.98 & 2.5\% [0.0, 54.9] & 0.0\% [0.0, 0.0] \\
 & new & 0.9568 & 1.1\% [0.4, 1.8] & 0.2\% [0.2, 0.2] \\
\addlinespace
SICAPv2 & old & 0.98 & 0.2\% [0.0, 56.1] & 0.0\% [0.0, 0.0] \\
 & new & 0.9196 & 0.1\% [0.0, 0.1] & 0.0\% [0.0, 0.0] \\
\addlinespace
OCTDL & old & 0.98 & 2.7\% [0.0, 8.1] & 0.0\% [0.0, 0.0] \\
 & new & 0.9707 & 2.7\% [1.5, 3.9] & 3.6\% [3.6, 3.6] \\
\addlinespace
LIMUC$^\ddagger$ & old & 0.98 & 0.1\% [0.0, 3.3] & 0.0\% [0.0, 0.0] \\
 & new & 0.9415 & 1.1\% [0.7, 1.6] & 0.1\% [0.1, 0.1] \\
\bottomrule
\end{tabular}
\end{table}

\begin{table}[H]
\centering
\caption{Near-duplicate sensitivity, continued from \tableref{tab:neardup}: MSP $\Deltabb$ (all-cell median) and its $z$, before$\to$after filtering.}\label{tab:neardup-b}
\begin{tabular}{llcc}
\toprule
Dataset & Rule & MSP $\Deltabb$ (all) & $z$ (all) \\
\midrule
BreakHis & old & 0.088$\to$0.076 & 2.64$\to$2.28 \\
 & new & 0.088$\to$0.086 & 2.64$\to$2.56 \\
\addlinespace
capsule & old & 0.221$\to$0.191 & 4.19$\to$3.63 \\
 & new & 0.221$\to$0.204 & 4.19$\to$3.87 \\
\addlinespace
brain MRI & old & 0.031$\to$0.022 & 1.21$\to$0.83 \\
 & new & 0.031$\to$0.031 & 1.21$\to$1.21 \\
\addlinespace
ISIC$^\dagger$ & old & 0.049$\to -$0.028 & 7.90$\to -$4.48 \\
 & new & 0.049$\to -$0.018 & 7.90$\to -$2.83 \\
\addlinespace
Camelyon17 & old & 0.151$\to -$0.066 & 2.45$\to -$1.32 \\
 & new & 0.151$\to$0.142 & 2.45$\to$2.28 \\
\addlinespace
Cholec80$^\dagger$ & old & 0.023$\to$0.023 & 4.53$\to$4.53 \\
 & new & 0.023$\to$0.023 & 4.53$\to$4.47 \\
\addlinespace
BRACS & old & 0.183$\to$0.170 & 14.12$\to$13.11 \\
 & new & 0.183$\to$0.183 & 14.12$\to$14.07 \\
\addlinespace
SICAPv2 & old & 0.146$\to$0.138 & 6.05$\to$5.70 \\
 & new & 0.146$\to$0.146 & 6.05$\to$6.06 \\
\addlinespace
OCTDL & old & 0.015$\to$0.011 & 2.22$\to$1.44 \\
 & new & 0.015$\to$0.020 & 2.22$\to$3.00 \\
\addlinespace
LIMUC$^\ddagger$ & old & 0.019$\to$0.018 & 4.83$\to$4.70 \\
 & new & 0.019$\to$0.018 & 4.83$\to$4.59 \\
\bottomrule
\end{tabular}

\begin{flushleft}
$^\dagger$All cells flagged; not counted.
$^\ddagger$LIMUC: retrain does not reproduce DenseNet-121 (6/18 cells; max $|\Delta$AUROC$|=0.114$); MSP/$z$ use the unfiltered values from the same retrain.
OCTDL new-rule $\tau$ after dropping exact cross-patient train--train clones (cos$\ge$0.9999). Per-cell values are in the analysis repository.
\end{flushleft}
\end{table}

\begin{table}[h]
\centering
\caption{Camelyon17 backbone channel, both folds: $\Deltabb$, median over seeds 42--44. bc:
AUROC below $0.5$ on both seen and unseen slides; $^c$: below the accuracy gate. ViM in this
table comes from an earlier run with $D=d-C$, unlike the reference dimension of the main
tables; for ResNet-50 it is not reported because its value changes with the number of BLAS
threads. Accuracy on seen / unseen slides: ResNet-50 0.99 / 0.92 (fold 0) and 1.00 / 0.65 (fold 1);
ConvNeXt-T 1.00 / 0.97 and 1.00 / 0.72; DenseNet-121 1.00 / 0.92 and 1.00 / 0.69.}
\label{tab:retrain-full}
\begin{tabular}{@{}llcccccc@{}}
\toprule
Backbone & Fold & MSP & Energy & ReAct & Maha & $k$NN & ViM \\
\midrule
ResNet-50    & 0 & $+0.161$\,bc & $+0.140$\,bc & $+0.262$ & $+0.053$ & $+0.134$ & --- \\
             & 1$^c$ & $+0.139$\,bc & $+0.140$\,bc & $+0.210$ & $+0.129$ & $+0.228$ & --- \\
ConvNeXt-T   & 0 & $+0.137$ & $+0.112$ & $+0.169$ & $+0.111$ & $+0.143$ & $+0.085$ \\
             & 1$^c$ & $+0.214$ & $+0.226$ & $+0.126$ & $+0.207$ & $+0.238$ & $+0.159$ \\
DenseNet-121 & 0 & $+0.130$\,bc & $+0.121$\,bc & $+0.190$ & $+0.079$ & $+0.139$ & $+0.070$ \\
             & 1$^c$ & $+0.219$ & $+0.220$ & $+0.221$ & $+0.105$ & $+0.199$ & $+0.082$ \\
\bottomrule
\end{tabular}
\end{table}

\section{Datasets beyond Camelyon17}
\label{app:breadth}
\tableref{tab:breadth} summarises the scorer channel on six further datasets. Splits follow
each dataset's standard practice (Table~\ref{tab:data}); the capsule frame-level split is the
one used in prior work~\cite{li2023capsule,elghany2024capsule}, under which detectors that
look competent on frames of fitted videos (AUROC $0.71$--$0.88$) are near chance on new
videos. On chest X-rays, seen-versus-unseen patient contrasts are dominated by case mix
(multi-image patients are sicker), which is why $\Deltafit$ compares two fits on the same
images; only RAD-DINO $k$NN is neither near chance nor at ceiling, and RAD-DINO's pretraining
included NIH ChestX-ray14 (its exposure is symmetric across the two halves, so $\Deltafit$
remains a scorer-channel measurement). UNI's pretraining leaves out public collections such as CAMELYON and Virchow2 used Memorial Sloan Kettering slides. DINOv2 (LVD-142M web images) and CONCH~v1.5 (image--caption pairs, largely from PubMed) document no such exclusion, and CONCH may have seen BreakHis images reproduced in papers; such exposure would affect seen and unseen patients alike. Of the further pathology FMs we extracted,
Prov-GigaPath~\cite{xu2024gigapath} documents a private pretraining set, while
Phikon-v2~\cite{filiot2024phikonv2} (public cohorts, no slide manifest) and
H-optimus-0~\cite{saillard2024hoptimus} (undisclosed) are flagged; we report no numbers for
them. Per-backbone cells with jackknife intervals are in the analysis repository.

\begin{table}[t]
\centering
\caption{Scorer channel beyond Camelyon17: median Mahalanobis $\Deltafit$ over backbones
whose cells are not at chance or ceiling. ``CI $>0$'': cells whose jackknife interval
excludes $0$. Capsule: frame-level split as in prior
work~\cite{li2023capsule,elghany2024capsule}. BreakHis, ISIC and DermaMNIST: CNN backbones; both fits are halves. Brain MRI, capsule and
CXR: the leaky fit uses all training groups, the disjoint fit leaves out the groups whose
images are evaluated, and Groups/fit is the size of that disjoint fit, so it is not half of
$n_{\text{groups}}$ in \tableref{tab:data}.
$^{\ast}$RAD-DINO $k$NN; Mahalanobis is at ceiling ($+0.02$).}
\label{tab:breadth}
\begin{tabular}{@{}lllrcc@{}}
\toprule
 & & & Groups & & \\
Dataset & Modality & Group & per fit & $\Deltafit$ & CI $>0$ \\
\midrule
BreakHis   & histopathology & patient & 26--33 & $+0.20$ & 60/60 \\
ISIC 2019  & dermoscopy     & lesion  & ${\sim}5{,}500$ & $+0.04$ & 12/12 \\
DermaMNIST & dermoscopy     & lesion  & ${\sim}2{,}800$ & $+0.02$ & 12/12 \\
Brain MRI~\cite{cheng2015brain} & MRI slices & patient & 60 & $+0.04$ & 6/6 \\
Capsule~\cite{smedsrud2021kvasir} & video frames & video & 13--14 & $+0.24$ & 4/4 \\
NIH CXR14~\cite{wang2017chestxray} & radiograph & patient & ${\sim}19{,}000$ & $+0.09^{\ast}$ & 1/1 \\
\bottomrule
\end{tabular}
\end{table}

\subsection{Kermany OCT: a shift between release versions}
\label{app:kermany}

Kermany OCT has a high patient leak rate ($87.9\%$ of evaluation images; \tableref{tab:data}), yet its
scorer-channel effect is small (median over CNNs: Mahalanobis $\Deltafit=+0.026$, $k$NN
$+0.028$; every CNN interval excludes 0). Its threshold analysis, by contrast, initially
suggested the most severe failure of any dataset: Mahalanobis accepted only $44\%$ of
ID images from ``new'' patients at a threshold set for $95\%$. The cause is not new
patients.

The new-patient pool combines two sources: patients from the same v2 release who are
absent from training ($n=86$ images), and images added in a later release, v3
($n=750$). \tableref{tab:kermany} separates them.

\begin{table}[h]
\centering
\caption{Kermany OCT: realised coverage at a threshold set for $95\%$ on seen patients
(median over 8 CNNs), split by source of the ``new'' images.}
\label{tab:kermany}
\begin{tabular}{@{}lccc@{}}
\toprule
& Seen patients & New patients, v2 ($n=86$) & Added in v3 ($n=750$) \\
\midrule
Mahalanobis & 0.949 & 0.890 & 0.392 \\
$k$NN       & 0.949 & 0.878 & 0.495 \\
MSP         & 0.949 & 0.872 & 0.697 \\
\midrule
Accuracy    & 0.99--1.00 & 0.99--1.00 & 0.97--0.99 \\
\bottomrule
\end{tabular}
\end{table}

Almost the entire collapse comes from the v3 images. It persists after matching class
proportions, and accuracy stays near ceiling, so the classifier is not failing on them:
the monitor reacts to a shift in source or packaging between releases. New patients
from the same release lose only $6$--$8$ points of coverage, but with $86$ images (8 of
them CNV) this estimate is underpowered. The same confound affects detector rankings:
all eight ranking changes in the seen-versus-new contrast are significant, but they use
the mixed v2+v3 pool, and the retrain arm shows none (0/8).

We therefore report Kermany only here. The episode is itself a warning: a dataset
assembled across releases can produce an apparent ``new patient'' failure that is a
version artefact, and group-aware evaluation should record the release of every image.

\subsection{Beyond pathology in WILDS: iWildCam and RxRx1}
\label{app:wilds}

The main text focuses on medical data. Two further WILDS datasets~\cite{koh2021wilds}
test whether the scorer channel is specific to histopathology.
\emph{iWildCam}~\cite{beery2018terra} groups camera-trap images by location; its ID
validation split reuses training locations. \emph{RxRx1}~\cite{sypetkowski2023rxrx1}
groups fluorescence images by experiment, with the official ID test drawn from a second
site of the training experiments. Protocols, scores and gates are those of
\sectionref{sec:setup}, with the same eight CNNs at seed 42; \tableref{tab:wilds} summarises
them.

\begin{table}[h]
\centering
\caption{WILDS beyond Camelyon17: scorer-channel $\Deltafit$ (median over eight CNNs)
and ranking behaviour. $R$: share of the seen-group gap retained by unseen samples from
seen groups (group-level rather than sample-level memorisation when $R$ is large). ViM uses
the reference subspace dimension for Camelyon17 (as in \tableref{tab:camelyon}) and $D=d-C$
for iWildCam.
Intervals were not computed for these datasets.}
\label{tab:wilds}
\begin{tabular}{@{}lcccc>{\raggedright\arraybackslash}p{3.1cm}l@{}}
\toprule
Dataset (group) & Maha & $k$NN & ViM & ReAct & Detector ranking & $R$ \\
\midrule
Camelyon17 (slide), ref.\ & $+0.127$ & $+0.108$ & $+0.095$ & $+0.001$ & feature family stays ahead & 0.93 \\
iWildCam (location) & $+0.28$ & $+0.25$ & $+0.14$ & $\approx0$ & winner changes on 8/8 & 0.58 \\
RxRx1 (experiment)  & \multicolumn{3}{c}{$\approx+0.06$ to $+0.09$} & --- & near chance; no claim & 0.61 \\
\bottomrule
\end{tabular}
\end{table}

\paragraph{iWildCam.}
The scorer channel is larger than on Camelyon17: median Mahalanobis $\Deltafit=+0.28$
(range $+0.16$ to $+0.36$ over eight backbones), $k$NN $+0.25$, ViM $+0.14$, ReAct
$\approx0$. It also reorders detectors. When the scorer has seen the evaluation
locations, $k$NN is the best detector on all eight backbones. When it has not, Energy
wins on six and ELogitNorm on two; the median Kendall $\tau_b$ between the two rankings
is $-0.05$ (per backbone $-0.43$ to $+0.05$). This is the clearest leaderboard change in
our study, and it occurs on natural images rather than medical data. Logit-score
within-model gaps of $+0.13$ to $+0.17$ are confounded: accuracy on unseen locations is
below $0.8$. Colour ablation reduces $\Deltafit$ by only $7$--$10\%$ with accuracy
largely preserved, so the location signal is not primarily colour.

\paragraph{RxRx1.}
Under our training budget, detectors are near chance (median AUROC $0.45$--$0.56$ across
the seven scores), so the gates exclude most cells. The remaining Mahalanobis and $k$NN
cells show $\Deltafit\approx+0.06$ to $+0.09$, but on detectors this weak the effect has
no practical reading. We report RxRx1 for completeness and draw no conclusion from it.
Cross-fitting matches the group-disjoint reference on RxRx1 trivially for the same
reason.

\section{Benchmark split audit}
\label{app:audit}
\tableref{tab:audit} gives the leak rate of public benchmark splits: the share of a list's
images whose group also has images in the training list, from released split lists and
metadata only (no pixel matching).
Test lists only; all validation lists of the three OpenMIBOOD benchmarks are $0\%$ except
ChestMNIST valid ($0.03\%$, one patient).

\begin{table}[h]
\centering
\caption{Benchmark split audit (leak rate of each test list against the training list).}
\label{tab:audit}
\begin{tabular}{@{}ll>{\raggedright\arraybackslash}p{3.3cm}>{\raggedleft\arraybackslash}p{2.3cm}r@{}}
\toprule
Benchmark & Group & List & Images & Leak \\
\midrule
OpenMIBOOD MIDOG   & case    & ID test; cs-ID 1b, 1c & 251; 2{,}956; 2{,}946 & $0\%$ \\
OpenMIBOOD PhaKIR  & video   & ID test & 427 & $0\%$ \\
                   &         & cs-ID heavy / medium smoke & 891 / 822 & $82.7\%$ / $82.8\%$ \\
OpenMIBOOD OASIS-3 & subject & ID test; cs-ID scanner & 181; 83 & $0\%$ \\
                   &         & cs-ID T2w & 582 & $79.4\%$ \\
DermaMNIST         & lesion  & test & & $34.6\%$ \\
ChestMNIST         & patient & test & & $0\%$ \\
\bottomrule
\end{tabular}
\end{table}

Four of the five videos in PhaKIR's smoke lists also appear in training;
OASIS-3 T2w volumes come from the same subjects and sessions as T1w training volumes. On
OASIS-3, $66.9\%$ of the CT near-OOD volumes come from training subjects (different
sessions). MIDOG++ has no patient field, so the group is the case, and a $0\%$ case-level
leak does not exclude two cases from the same animal. ChestMNIST patient IDs come from a
pixel-matched map rather than metadata. OCTMNIST and PneumoniaMNIST have no released
index-to-source map, and the remaining MedMNIST sets carry no group IDs, so they were not
audited.

\section{Remedies that do not work, and a predictor that fails}
\label{app:remedies}

We tested simple alternatives to group-disjoint evaluation against a fixed bar,
on the three WILDS datasets (Camelyon17, iWildCam, RxRx1). A remedy passes a dataset if
its median AUROC is within $0.02$ of the group-disjoint reference and the detector
ranking agrees with it (Kendall $\tau\ge0.8$); it passes overall if it passes on at
least two of three datasets. This bar was set when RxRx1 was still expected to be
informative; its detectors turned out to be near chance (Appendix~\ref{app:wilds}), so a pass
or fail on RxRx1 carries little information, and the conclusions below rest on Camelyon17
and iWildCam.

\paragraph{Feature centring, batch correction, stain normalisation.}
Removing per-group feature means, applying batch correction, or stain-normalising the
input passes on none of the three datasets, and it reorders detectors relative to the
group-disjoint reference. Removing the group signal from the representation does not
reproduce what a group-disjoint evaluation measures.

\paragraph{Excluding same-group neighbours from $k$NN.}
Ignoring training neighbours from the query's own group at test time passes on one of
three datasets. It requires group labels at test time, which deployment does not have.

\paragraph{Stain ablation as a mechanism test.}
Macenko normalisation~\cite{mackenko2009stain} and grayscale conversion reduce the
Camelyon17 median $\Deltafit$ by $77$--$80\%$. They also reduce ID accuracy from $0.996$
to $0.56$--$0.60$. With a broken classifier, the reduction cannot be attributed to
stain, so we draw no conclusion about stain as the carrier of slide identity. On
iWildCam, where colour is not the dominant group cue, colour ablation reduces $\Deltafit$
by only $7$--$10\%$ with accuracy largely preserved.

\paragraph{A cheap predictor of the inflation.}
We tested three surrogate statistics that could stand in for a group-disjoint
evaluation: linear group-probe accuracy, the fraction of same-group nearest neighbours,
and the distance between training and ID feature centroids. None meets the bar
($|\rho|\ge0.6$ with $\Deltafit$ and leave-one-dataset-out MAE $<0.03$); observed
$|\rho|$ lies in $[0.24,0.36]$. In hindsight, none of the three accounts for the number
of groups, on which $\Deltafit$ depends (\sectionref{sec:mechanism}), and group-probe
accuracy is the quantity that fails to track $\Deltafit$ across backbones
(Section~\ref{sec:mechanism}). Measuring AUROC on a group-disjoint protocol remains
necessary.

\section{Analysis decisions, estimands and statistics}
\label{app:prereg}
\begin{enumerate}[leftmargin=*,itemsep=1pt,topsep=2pt]
\item \emph{Intervals.} A fixed-score cluster bootstrap under-covers once $\Delta>0$
  (Appendix~\ref{app:coverage}); inference uses the refit-aware grouped jackknife, and
  both intervals are reported.
\item \emph{Retrain fold.} Fold 0 is primary because fold 1 fails the $0.8$ accuracy
  flag; fold 1 is reported in Appendix~\ref{app:retrain}.
\item \emph{Seeds.} The eight-CNN scorer-channel table shows seed 42; seeds 43--44 of all
  eight CNNs are reported beside it (Appendix~\ref{app:scores}). The retrained backbone-channel
  cells use seeds 42--44; on LIMUC they include DenseNet-121. The fine-tuned CNNs of BRACS and SICAPv2 use seeds 42--44 for the threshold analysis; the frozen foundation models use closed-form heads on fixed features, so their results do not depend on the seed.
\item \emph{Precision.} All Mahalanobis results use float64 (Appendix~\ref{app:scores}).
\item \emph{Chest X-ray competence.} Backbones count as competent if macro AUROC on seen
  patients is $\ge0.75$ (CNNs) or a linear probe reaches $\ge0.70$ (FMs). A loss-based
  criterion carried over from single-label training is ill-defined for multi-label BCE
  and was not used.
\item \emph{Kermany.} Reported here only, because its threshold failure traces to a
  release-version shift (Appendix~\ref{app:kermany}).
\item \emph{Exploratory analyses.} The fold-count check (\tableref{tab:folds}) and the
  partial-fit dose (Appendix~\ref{app:model}) are exploratory.
\item \emph{MIDOG++.} The threshold procedure, its design choice of ten calibration groups (made on
  the development datasets) and the deployment scorer were applied unchanged; no parameter
  was tuned on MIDOG++. Nothing beyond this statement documents when these choices were made.
\item \emph{Post hoc analyses.} Added after seeing results: the detection comparison at
  matched coverage (\sectionref{sec:fix}), the three checks of the Oh et al.\ rerun
  (\sectionref{sec:res-conclusions}, Appendix~\ref{app:published}), the cross-fit flag of
  \tableref{tab:weighting}, and the case-level view and dual threshold of
  Appendix~\ref{app:cases}.
\end{enumerate}
\subsection{What each comparison measures}
\label{app:estimands}
\tableref{tab:estimands} lists, for each comparison in the paper, what differs between its two
arms and which channel of group overlap it isolates (\sectionref{sec:channels}).

\begin{table}[H]
\centering
\caption{What each comparison measures.}
\label{tab:estimands}
\begin{tabular}{@{}p{3.3cm}p{6.6cm}p{3.5cm}@{}}
\toprule
Comparison & What differs & Isolates \\
\midrule
$\Deltafit$ (\tableref{tab:camelyon}) & same backbone and fit size; groups in or out of the fit & scorer channel \\
$\Deltabb$, logit scores & same retrained model; groups in or out of training & backbone channel \\
$\Deltabb$, feature scores & as above, groups also in the fit & both channels \\
V0 vs V1 coverage & calibration groups seen by both, or by neither (Camelyon17: V1 fit on fewer slides) & both channels (+ fit size) \\
Cross-fit vs V1 & scorer channel removed in both; backbone saw the calibration groups only under cross-fit; fold fits are smaller and their scores may differ in scale & backbone channel, if fit size and score scale do not matter \\
\bottomrule
\end{tabular}
\end{table}

\begin{table}[H]
\centering
\caption{Protocol map: what the backbone and the scorer have seen in each test.}
\label{tab:protocol}
\begin{tabular}{@{}p{2.8cm}p{3.7cm}p{3.7cm}p{3.2cm}@{}}
\toprule
Test & Backbone exposure & Scorer exposure & Goal \\
\midrule
Scorer channel ($\Deltafit$) & same backbone for seen and unseen groups & seen groups in the fit, unseen out & size of the scorer channel \\
Backbone channel ($\Deltabb$) & retrained model; groups in or out of training & none for logit scores; as the backbone for feature scores & backbone channel against a placebo \\
V0 / V1 deployment & V0: calibration groups in training; V1: not & V0: calibration groups in the fit; V1: not & coverage on new groups \\
Published rerun & as published, or group-level split & as published & whether conclusions change \\
\bottomrule
\end{tabular}
\end{table}

\subsection{Statistical details}
\label{app:stats}
This section holds the statistical details summarised in \sectionref{sec:stats}.
We report effects with intervals instead of pass/fail thresholds. On real data the jackknife's standard error matches the
split-to-split variability of the placebo statistic (ratio $0.72$--$1.05$). In the retrained-model
analysis the OOD side is resampled in blocks of images rather than by slide, so its
intervals may be slightly narrow. We report group-weighted metrics because a few large
groups can dominate pooled values. Cells are flagged rather than deleted; they stay in the
per-cell results, and where a median leaves them out we say so. We flag three kinds of cells. The first is near chance, with AUROC in $[0.45,0.55]$ under both variants. The second is the accuracy flag: a model or cell is flagged when its accuracy on unseen or new groups is below $0.8$, because seen and unseen groups then differ in difficulty; on OCTDL, LIMUC and Cholec80, whose classes are imbalanced, a model is also flagged when its balanced accuracy on new groups is below $0.6$. We apply this flag to the backbone channel, the published-method reruns and the additional datasets. The third is ViM where its fit is ill-defined, with fewer fit images or a lower covariance rank than its subspace dimension.
The primary analyses are threshold coverage (\figureref{fig:hero}, \tableref{tab:q9rows}) and
the two channel measurements (Tables~\ref{tab:camelyon} and~\ref{tab:backbone}); the rest (published-method
reruns, the model of \sectionref{sec:mechanism}, threshold variants, subgroups) are secondary,
and analyses added after seeing results are labelled post hoc. Of the comparisons, $\Deltafit$ isolates the scorer channel, $\Deltabb$ on logit scores the
backbone channel, and V0 versus V1 both (\tableref{tab:estimands}); analysis choices are listed in Appendix~\ref{app:prereg}.

\section{Pooled versus group-weighted metrics, and subgroups}
\label{app:weighting}
Pooled metrics weight every image equally; group-weighted ones give every group (slide,
patient, video) the same total weight. \tableref{tab:weighting} compares them on the
retrained CNNs of the backbone channel (three CNNs $\times$ seeds 42--44 $\times$ two folds). These cells differ from those of \tableref{tab:camelyon} (eight CNNs, seed 42,
standard training) and \tableref{tab:breadth} (standard splits), so their $\Deltafit$ values
differ in level; the table is meant for the pooled-versus-weighted comparison within the
same cells. No dataset median changes sign. On Camelyon17 the scorer channel shrinks most
(\tableref{tab:camelyon}: $+0.127\to+0.070$), because its slides
differ by more than an order of magnitude in patch count (one slide holds $16.5\%$ of the
40-slide pool); the CIs narrow at the same time, so more \tableref{tab:camelyon} intervals
exclude zero after weighting. The order of leaky and group-disjoint coverage is unchanged in
every dataset. The count of cells whose best detector changes between the leaky and the
disjoint comparison rises from 39 to 43 of 90 (\tableref{tab:ranking}).

\paragraph{Camelyon17 coverage across analyses.} The paper's primary coverage figures are
medians over cells of each cell's median over 200 random splits (Q9 in
\tableref{tab:recon}). Means over cells and splits are lower, because single splits have a
long lower tail (the 5th percentile of CNN coverage under V0 is $0.46$--$0.58$).
Group-weighting is available as a mean, so it is compared with the pooled mean of the same
splits. The earlier seven-backbone analysis (R4, \tableref{tab:thr-full}) gives the
per-backbone and per-slide detail (for UNI with $k$NN, $70\%$ of new slides exceed a $10\%$
false-alarm rate and the worst reaches $93\%$). The false alarms per 100 images for capsule and BreakHis come from all models and
scores of the threshold analyses on those datasets. In every analysis and under both weightings,
V0 covers less than V1 on Camelyon17.

\begin{table}[h]
\centering
\caption{Camelyon17 coverage on new slides (target $0.95$), V0 $\to$ V1, in every analysis that
reports it. By slide: every slide weighted equally.}
\label{tab:recon}
\begin{tabular}{@{}llcccc@{}}
\toprule
Statistic & Weighting & CNN Maha & CNN $k$NN & FM Maha & FM $k$NN \\
\midrule
\multicolumn{6}{@{}l}{\emph{Q9: 13 backbones, 200 splits}} \\
median & pooled & $0.868\to0.960$ & $0.893\to0.960$ & $0.928\to0.947$ & $0.813\to0.951$ \\
mean & pooled & $0.798\to0.898$ & $0.832\to0.912$ & $0.883\to0.928$ & $0.812\to0.905$ \\
mean & by slide & $0.886\to0.939$ & $0.897\to0.943$ & $0.924\to0.946$ & $0.888\to0.942$ \\
\midrule
\multicolumn{6}{@{}l}{\emph{R4: 7 backbones, 20 partitions}} \\
mean & pooled & \multicolumn{2}{c}{Maha $0.829\to0.917$} & \multicolumn{2}{c}{$k$NN $0.793\to0.905$} \\
mean & by slide & \multicolumn{2}{c}{Maha $0.900\to0.945$} & \multicolumn{2}{c}{$k$NN $0.883\to0.945$} \\
\bottomrule
\end{tabular}
\end{table}

\begin{table}[h]
\centering
\caption{Pooled $\to$ group-weighted medians, both channels, over retrained CNN cells (3 CNNs
$\times$ seeds 42--44 $\times$ 2 folds) that pass the accuracy gate and are not near chance, as
in \tableref{tab:backbone}. $^\dagger$The $\Deltafit$ of these cells compares a fit on all 15
slides of a fold with cross-fits on halves. In fold 0 the two largest slides, $62\%$ of the
training patches, fall in one half; under the other half's fit their patches look less
typical than hospital-2 OOD patches (AUROC $0.04$--$0.13$, against $0.79$--$0.99$ under the full
fit), so this $\Deltafit$ reflects how atypical those two slides are to a fit without them,
not group overlap. In the other datasets the two
halves differ by at most $56{:}44$ in images, and their rows are not affected. This
$\Deltafit$ is also a different estimand from \tableref{tab:camelyon}, which holds fit size
fixed (post hoc flag).}
\label{tab:weighting}
\begin{tabular}{@{}lcccc@{}}
\toprule
Dataset & $\Deltabb$ MSP & $\Deltabb$ Maha & $\Deltafit$ Maha & $\Deltafit$ $k$NN \\
\midrule
BreakHis   & $0.088\to0.075$ & $0.131\to0.114$ & $0.098\to0.091$ & $0.073\to0.069$ \\
Camelyon17 & $0.137\to0.077$ & $0.079\to0.088$ & flagged$^\dagger$ & flagged$^\dagger$ \\
Capsule    & $0.238\to0.226$ & $0.345\to0.255$ & $0.398\to0.369$ & $0.334\to0.329$ \\
\bottomrule
\end{tabular}
\end{table}

\subsection{Subgroups}
\label{app:subgroups}
A subgroup is \emph{hidden} in a split when its false-alarm rate on new groups at the leaky
threshold exceeds twice the overall rate while the standard split would not flag it
(\tableref{tab:subgroups}). The group-disjoint threshold lowers these rates by $2$--$6\times$
but the same subgroups stay above twice the overall V1 rate in $20$--$52\%$ of splits; V1 fixes
the overall level and leaves the subgroup ranking in place. Under V1 the worst subgroup's median coverage is
$0.88$--$0.94$, and in $42$--$64\%$ of (backbone, split) pairs some subgroup is below $0.90$
($24$--$62\%$ under V1-PAC).

\begin{table}[h]
\centering
\caption{Subgroups hidden by the standard split (median model). FA: false-alarm rate.}
\label{tab:subgroups}
\begin{tabular}{@{}llcccc@{}}
\toprule
 & & FA new & FA seen & hidden & FA new \\
Subgroup & Score & (V0) & (V0) & share & (V1) \\
\midrule
Camelyon17 hospital 4, tumour & $k$NN & 0.377 & 0.018 & 0.47 & 0.143 \\
Camelyon17 hospital 4, tumour & Maha & 0.288 & 0.026 & 0.41 & 0.072 \\
Capsule, reduced mucosal view & Maha & 0.782 & 0.011 & 0.39 & 0.209 \\
Capsule, reduced mucosal view & $k$NN & 0.697 & 0.006 & 0.32 & 0.117 \\
BreakHis, tubular adenoma & $k$NN & 0.121 & 0.025 & 0.12 & 0.057 \\
\bottomrule
\end{tabular}
\end{table}

\section{Detector comparisons and published methods}
\label{app:ranking}
\tableref{tab:ranking} counts cells in which the best of the seven scores differs between the
leaky and the group-disjoint comparison. The upper block uses the retrained models (both
channels; 90 cells), the lower block fixed backbones (scorer channel only). Near-chance cells
are kept; removing them changes no count in the table. Counting only cells that pass the
accuracy gate gives 14/18 (brain MRI), 11/18 (BreakHis), 4/5 (capsule), 0/9 (Camelyon17);
no ISIC 2019 cell passes.

\begin{table}[h]
\centering
\caption{Cells whose top detector changes (leaky vs group-disjoint) and median Kendall
$\tau_b$ between the two rankings, pooled and with every group weighted equally.}
\label{tab:ranking}
\begin{tabular}{@{}lcccc@{}}
\toprule
& \multicolumn{2}{c}{Top-1 changes} & \multicolumn{2}{c}{median $\tau_b$} \\
\cmidrule(lr){2-3}\cmidrule(lr){4-5}
Dataset & pooled & weighted & pooled & weighted \\
\midrule
Capsule video & 13 / 18 & 17 / 18 & 0.333 & $-0.057$ \\
Brain MRI & 14 / 18 & 14 / 18 & 0.867 & 0.867 \\
BreakHis & 11 / 18 & 12 / 18 & 0.619 & 0.476 \\
Camelyon17 & 0 / 18 & 0 / 18 & 1.000 & 0.952 \\
ISIC 2019 & 1 / 18 & 0 / 18 & 0.810 & 0.810 \\
\emph{Retrained, total} & 39 / 90 & 43 / 90 & & \\
\midrule
BreakHis, scorer channel (CNNs, 5 splits) & 59 / 60 & 58 / 60 & 0.143 & 0.143 \\
Camelyon17, frozen FMs & 6 / 21 & 3 / 21 & 0.905 & 1.000 \\
iWildCam (non-medical) & 8 / 8 & 8 / 8 & $-0.048$ & 0.095 \\
\bottomrule
\end{tabular}
\end{table}

\subsection{Detector comparisons: details}
\label{app:detector-extra}
\paragraph{Checks on the Oh et al.\ reimplementation.} Three post hoc checks do
not explain the gap away (Appendix~\ref{app:published}): it grows as our image-split runs approach
the published accuracy; it changes by at most $0.010$ when the class with two training patients
is removed; and every detector's gap stays positive with a patient-disjoint validation set.

\paragraph{Retrained models.} Across the retrained models, the top detector changes in
14 of 18 brain MRI cells, 13 of 18 capsule cells and 11 of 18 BreakHis cells, but in none
of 18 on Camelyon17 and 1 of 18 on ISIC 2019, where one family leads under both splits; with
groups weighted equally the count rises from 39 to 43 of 90 cells (\tableref{tab:ranking}).
Restricted to unflagged cells, the top detector still changes in 14 of 18
brain MRI, 11 of 18 BreakHis and 4 of 5 capsule cells, and in none of 9 on Camelyon17; every ISIC 2019 cell is flagged.

\paragraph{Where the effect is small.}
Dermatology shows small effects, as \sectionref{sec:mechanism} predicts for groups of one
or two images: under lesion-level splits, \citet{narayanaswamy2023know} move by $-0.027$ and
our rerun of \citet{mehta2022skin}, which falls $3.8$--$14.9$ points short of the published
AUROCs, by $-2.3$ to $+2.4$ points, both within the seed spread (Appendix~\ref{app:published}).

\subsection{Published methods rerun}
\label{app:published}

\begin{table}[h]
\centering
\caption{\citet{oh2024pathood} on BreakHis, our reimplementation (ViT-B/16; 4
configurations $\times$ 10 seeds per split). R: split over images, as published; G: split
over patients. R$-$G with 95\% CI over seeds. All G runs fall below the accuracy gate,
which is the condition the image split hides.}
\label{tab:a6}
\begin{tabular}{@{}lcccc@{}}
\toprule
 & Published & R (images) & G (patients) & R$-$G \\
\midrule
Balanced accuracy & 0.951 & 0.810 & 0.371 & $+0.440$ $[+0.388,+0.486]$ \\
ViM AUROC         & 0.790 & 0.744 & 0.603 & $+0.141$ $[+0.120,+0.165]$ \\
Mahalanobis AUROC & 0.774 & 0.731 & 0.600 & $+0.131$ $[+0.110,+0.153]$ \\
$k$NN AUROC       & 0.722 & 0.700 & 0.587 & $+0.114$ $[+0.088,+0.138]$ \\
\bottomrule
\end{tabular}
\end{table}
\paragraph{Oh et al.\ (MICCAI 2024), BreakHis.}
The released code link no longer resolves, so we reimplemented the protocol from the paper:
ViT-B/16 and ResNet-50, four open-set configurations, ten seeds, the paper's detectors, and
a split over ID images (R, as published) or over patients (G). The checkpoint rule is best
validation accuracy, every 25 iterations, on $10\%$ of training images; no test data are used. Our R runs fall short of the published
accuracy ($0.81$ vs $0.95$); $k$NN comes closest ($-0.022$ AUROC). Three post hoc checks:
(i) across runs, R$-$G grows with R's balanced accuracy (pooled Spearman $+0.39$ to $+0.62$
over detectors), so a closer reproduction would likely show a larger gap; (ii) phyllodes
tumour has two training patients under G in three configurations; removing its test images
changes R$-$G by at most $0.010$; (iii) R's validation images share patients with its test
set, G's do not; with a patient-disjoint validation set G's accuracy falls to $0.331$ and
R$-$G changes by at most $\pm0.021$ (ViM $+0.162$, Mahalanobis $+0.149$, $k$NN $+0.135$, MSP
$+0.059$), all positive. ResNet-50 trained poorly in our hands (R accuracy $0.31$; paper
$0.44$) and shows smaller gaps ($-0.012$ to $+0.060$). Applying the threshold
procedure to the G runs (4--8 held-out patients, below the ten-group minimum used elsewhere) moves median
Mahalanobis coverage from $0.865$ (worst run $0.49$) to $0.941$ (ViT).

\paragraph{Narayanaswamy et al.\ (MIDL 2023), DermaMNIST.}
Their released code covers MedMNIST only and their split files are no longer available; we
rebuilt a 90:10 image split ($39.5\%$ of evaluation images have their lesion in training) and
a lesion-disjoint one. Their energy-score code gives the same scores as ours on the same logits, and our energy
AUROC is $0.745$ against the published $0.755$. AUROC
changes by $-0.004$ (MSP) to $-0.027$ (energy) under the lesion split, within run-to-run
spread. Images of seen lesions score lower than those of unseen ones within the image split,
a case-mix effect.

\paragraph{Mehta et al.\ (MICCAI 2022), ISIC 2019.}
Our reproduction falls 3.8 to 14.9 points short of the published AUROCs at a
validation-selected checkpoint; selecting the checkpoint on the OOD test set, as the released
code does, brings the numbers closer. The image-to-lesion gap ranges from $-2.3$ to $+2.4$
points across four configurations, within the seed spread. The leaky threshold over-covers
($0.984$) and catches $3.5$--$8.3\%$ of OOD images; a threshold on held-out lesions gives
$0.952$ and $11.5$--$15.9\%$.

\paragraph{OpenMIBOOD PhaKIR (smoke frames).}
Rebuilding the frames from the original videos with the dataset's extraction script
reproduces 8 of 9 published cs-ID AUROCs within $0.01$ (ID macro F1 $80.19$ vs $80.08$). With
one unseen test video, a seen-versus-unseen effect cannot be separated from between-video
differences. A threshold set on frames of training videos covers $0.54$--$0.76$ of ID
frames of a held-out video, against $0.88$--$0.94$ when set on another held-out video (one
calibration video; flagged).

\section{The first-order model}
\label{app:model}
\paragraph{Derivation.}
With $z=\mu+b_g+e$ and a pooled covariance fitted on $G$ groups, the fitted precision is
$\hat\Sigma^{-1}$ with $\hat\Sigma=\hat\Sigma_{-g}+\tfrac1G b_gb_g^\top$ (shrinkage $s$ scales the
second term by $1-s$). Sherman--Morrison gives
$b_g^\top\hat\Sigma^{-1}b_g=q/(1+q/G)$ with $q=b_g^\top\hat\Sigma_{-g}^{-1}b_g$, which has the
distribution of the unseen statistic $u$. The within-group term is common to seen and
unseen images, so $\Delta M^2\approx u^2/(G+u)$, plus a mean-estimation term of order $2u/G$.
Shifting seen ID distances by $\Delta M^2$ changes AUROC by $\Delta M^2\,\mathbb{E}_I[f_O(M^2_I)]$
to first order. In isotropic simulations ($d=64$--$128$, $G=15$--$60$) the simulated gap lies
between the main term and the main plus mean term in 7 of 9 settings.

\paragraph{Tests.}
Retrospectively, across 129 Mahalanobis cells (BreakHis 85, Camelyon17 27, DermaMNIST 17),
Spearman $\rho$ between predicted and observed $\Deltafit$ is $0.93$ overall and $0.91$--$0.93$
within datasets; the observed-to-predicted ratio is $1.1$ (DermaMNIST, one image per lesion),
$2.4$ (BreakHis, about 64 images per patient) and $6.5$ (Camelyon17, about 6{,}600 patches per
slide). On the four-rung OOD ladder (26 cells), with predictions computed without observed
$\Deltafit$, no rung pair was inverted. Qualitative predictions of the model: $k$NN $\Deltafit$ falls as $k$ grows
(held in all 131 cells of a $k$ sweep); fitted scores inflate and unfitted ones do not (held
for Mahalanobis without shrinkage and $k$NN; percentile- and logit-based scores were exactly
$0$); Ledoit--Wolf shrinkage reduces the gap (missed on CNN features, held on FMs). A
second level of within-group structure (regions of a slide, magnifications of a patient)
explained a median $11\%$ (BreakHis) and $6\%$ (Camelyon17) of the remaining gap. Group count: adding a fourth hospital (40 slides) leaves the FM
values within $\pm0.015$. Dose (exploratory): with only $5\%$ of each slide's patches in the fit set, $\Deltafit$ already
reaches $36$--$89\%$ of its full value.

\paragraph{Decodability is not the mechanism.}
In a simulation with group offsets confined to high- or low-variance directions at matched
slide-probe accuracy, $k$NN inflates only when the offset lies in high-variance directions,
ViM only when it lies in low-variance ones, and Mahalanobis responds to the whitened size of
the offset (\tableref{tab:aniso}). On real backbones Mahalanobis $\Deltafit$ tracks the
between-slide share of feature variance (Spearman $0.71$) and is negatively correlated with probe accuracy ($-0.53$).

\begin{table}[h]
\centering
\caption{Simulation at matched decodability: $\delta=\Deltafit^{\text{high}}-\Deltafit^{\text{low}}$
(mean of 50 replicates). Predicted sign; cells where it held.}
\label{tab:aniso}
\begin{tabular}{@{}lrrrrl@{}}
\toprule
& \multicolumn{2}{c}{$d=768$} & \multicolumn{2}{c}{$d=2560$} & \\
\cmidrule(lr){2-3}\cmidrule(lr){4-5}
Score & $n/d{=}1$ & $10$ & $1$ & $10$ & Prediction \\
\midrule
$k$NN              & $+0.186$ & $+0.162$ & $+0.150$ & $+0.142$ & $\delta>0$ (4/4) \\
ViM                & $-0.015$ & $-0.098$ & $-0.042$ & $-0.088$ & $\delta<0$ (4/4) \\
Mahalanobis        & $-0.007$ & $-0.035$ & $-0.030$ & $-0.075$ & $\delta\approx0$ (1/4) \\
\bottomrule
\end{tabular}
\end{table}

\subsection{First-order model: caveats and dose}
\label{app:model-extra}
The 156 comparisons of \sectionref{sec:mechanism} are not independent: they come
from 26 backbone cells on two datasets, and they test only the ordering along one ladder per dataset, without testing magnitude. The model also explains the two ends of our data: dermatology, with about one
image per lesion, shows small effects; on a malaria-microscopy benchmark with distant OOD sets,
\citet{he2026pathosafe} found OOD AUROC changed by at most $0.002$ under slide-disjoint
re-splitting, as a low overlap density implies. The model is a ranking tool: it underestimates
the size of the gap by a factor that grows with images per group (median observed-to-predicted ratio $2.4$ on
BreakHis and $6.5$ on Camelyon17; Appendix~\ref{app:model}), and a second level of within-group structure did
not close that gap (Appendix~\ref{app:model}).

\paragraph{Group count and dose.}
As predicted, more fit slides shrink the Mahalanobis gap without closing it (4 to 20 slides:
$+0.110\to+0.072$) and leave $k$NN unchanged ($+0.09$ to $+0.11$); more patients alone do not
remove the effect (Appendix~\ref{app:model}).

\section{Threshold variants, spread and further results}
\label{app:pac}
\tableref{tab:q9rows} gives V0 and V1 coverage for every row summarised in \figureref{fig:hero} and
\sectionref{sec:fix}.

\begin{table}[h]
\centering
\caption{Coverage on new groups for all 16 dataset $\times$ backbone-family $\times$ score rows, at
targets $0.95$ (with V1's 5th percentile over splits), $0.90$ and $0.99$: median over models
(number in brackets; BreakHis CNNs are 8 architectures, 4 of them with two seeds) of each
model's median over 200 random group splits, pooled over images. Note: the shortfall is larger at a $90\%$ target and persists at $99\%$, where it multiplies the
false-alarm rate (capsule CNNs, Mahalanobis: $0.48$ and $0.86$). With every slide weighted equally, the Camelyon17 shortfall shrinks (mean V0 coverage
$0.89$--$0.92$, against $0.80$--$0.88$ pooled over the same splits) but does not disappear,
and the order of leaky and group-disjoint coverage is unchanged in every dataset;
Appendix~\ref{app:weighting} reconciles every Camelyon17 coverage figure in the paper
(\tableref{tab:recon}).}
\label{tab:q9rows}
\begin{tabular}{@{}lllccccccc@{}}
\toprule
& & & \multicolumn{3}{c}{target $0.95$} & \multicolumn{2}{c}{target $0.90$} & \multicolumn{2}{c}{target $0.99$} \\
\cmidrule(lr){4-6}\cmidrule(lr){7-8}\cmidrule(lr){9-10}
Dataset & Backbones & Score & V0 & V1 & V1 p5 & V0 & V1 & V0 & V1 \\
\midrule
Camelyon17 & CNNs (8) & Maha & 0.868 & 0.960 & 0.607 & 0.777 & 0.914 & 0.957 & 0.992 \\
Camelyon17 & CNNs (8) & $k$NN & 0.893 & 0.960 & 0.744 & 0.801 & 0.917 & 0.975 & 0.992 \\
Camelyon17 & FMs (5) & Maha & 0.928 & 0.947 & 0.875 & 0.839 & 0.899 & 0.985 & 0.989 \\
Camelyon17 & FMs (5) & $k$NN & 0.813 & 0.951 & 0.614 & 0.713 & 0.909 & 0.947 & 0.989 \\
BreakHis & CNNs (12) & Maha & 0.883 & 0.949 & 0.888 & 0.790 & 0.900 & 0.982 & 0.990 \\
BreakHis & CNNs (12) & $k$NN & 0.883 & 0.948 & 0.894 & 0.781 & 0.899 & 0.979 & 0.989 \\
BreakHis & FMs (5) & Maha & 0.918 & 0.949 & 0.908 & 0.851 & 0.897 & 0.984 & 0.989 \\
BreakHis & FMs (5) & $k$NN & 0.931 & 0.949 & 0.898 & 0.856 & 0.898 & 0.988 & 0.989 \\
Capsule & CNNs (4) & Maha & 0.630 & 0.949 & 0.745 & 0.480 & 0.898 & 0.862 & 0.989 \\
Capsule & CNNs (4) & $k$NN & 0.615 & 0.949 & 0.692 & 0.484 & 0.902 & 0.859 & 0.990 \\
Capsule & FMs (2) & Maha & 0.900 & 0.948 & 0.836 & 0.811 & 0.895 & 0.976 & 0.989 \\
Capsule & FMs (2) & $k$NN & 0.845 & 0.944 & 0.860 & 0.731 & 0.896 & 0.959 & 0.987 \\
Brain MRI & CNNs (4) & Maha & 0.912 & 0.956 & 0.809 & 0.854 & 0.906 & 0.987 & 0.998 \\
Brain MRI & CNNs (4) & $k$NN & 0.947 & 0.949 & 0.810 & 0.881 & 0.900 & 0.989 & 0.990 \\
Brain MRI & FMs (2) & Maha & 0.963 & 0.947 & 0.881 & 0.886 & 0.897 & 0.996 & 0.989 \\
Brain MRI & FMs (2) & $k$NN & 0.959 & 0.946 & 0.895 & 0.909 & 0.896 & 0.998 & 0.992 \\
\bottomrule
\end{tabular}
\end{table}

Images of one patient are correlated, so V1 has no finite-sample guarantee here: the Hoeffding bound of \citet{noonan2026exceedance} needs $\log 20/(2\cdot 0.05^2)\approx 599$ equal-sized groups for margin $0.05$ at confidence $0.95$. The six candidate rules are V1, the cross-fitted V2 and V3, a group-level conformal quantile (V4), and a Mondrian and a group-weighted variant. Over 42 cells and 200 splits, the variants' median distance of coverage from $0.95$ was V1
$0.003$, group-weighted $0.007$, Mondrian $0.012$, V3 $0.025$, V2 $0.026$, V4 $0.041$. V4
(group-level conformal quantile) is conservative everywhere ($0.987$--$0.998$) and vacuous with
eight or fewer calibration groups. Varying the number of calibration groups from 2 to 15, no
variant keeps $95\%$ of single calibrations within $\pm0.02$ of the target. V1-PAC sets the
threshold at the 10th percentile of thresholds from 1{,}000 bootstrap resamples of calibration
groups, each the group-weighted 5th percentile of its resample (every drawn group carries
equal weight); on data with very uneven groups its image-level coverage can therefore fall
below V1's (SICAPv2 ResNet-50: $0.89$--$0.92$). In development data it raises median coverage to
$0.963$--$0.988$ and the share of calibrations with coverage $\ge0.93$ (e.g.\ Camelyon17 FM
Mahalanobis $0.68\to0.91$), lowers detection in 15 of 16 rows, and leaves the Camelyon17 CNN
tail low (5th percentile $0.62$), where hospital differences exceed what resampling a few
calibration slides captures. On MIDOG++ it covered $0.972$--$0.990$.

\subsection{Predicting the spread of V1 coverage from within-group correlation}
\label{app:rhoI}
For a threshold set on $n_C$ calibration images and evaluated on $n_T$ test images, where calibration and test groups split a fixed pool, the large-sample variance of coverage is $p(1-p)\,D\,(1/n_C+1/n_T)$ with $p=0.05$ and the design effect $D=1+(\tilde m-1)\rho_I$~\cite{noonan2026exceedance}. Here $\tilde m=\sum_j n_j^2/n$ is the size-weighted mean group size and $\rho_I$ is the within-group correlation of the alarm indicator at the 5th percentile of the pooled scores. For each model and score, we estimated $\rho_I$ with the one-way ANOVA estimator on the pool of unseen groups that the 200 splits divide into calibration and test groups, and set negative estimates to 0 in $D$. We then divided, for each model, the observed standard deviation of V1 coverage over the 200 splits by the predicted one (median over splits) and report the median of these ratios for each row (\tableref{tab:rhoI}). The analysis reuses the stored scores and splits behind \tableref{tab:q9rows}, reproduces each split's stored threshold and coverage, and retrains no model. The table also gives SD$_{\text{obs}}$ pooled over the splits of all models in a row. Pooling adds the differences between models in spread and in median coverage. Relative to the median per-model standard deviation, it inflates SD$_{\text{obs}}$ most on Camelyon17 (up to $2.37$-fold, FMs with Mahalanobis) and BreakHis ($1.07$--$1.25$); on BRACS, OCTDL and LIMUC the models' median coverages differ by at most $0.004$ and the inflation is below $1\%$.

With one scorer for all splits, the per-model ratio is $0.65$--$1.46$ in every row, with the largest values for capsule CNNs ($1.29$--$1.46$; single models $1.07$--$2.11$) and brain MRI CNNs ($1.17$--$1.35$). Ratios below 1, as on BRACS, OCTDL and for the SICAPv2 and capsule FMs, mean that the formula overstates the spread. On Camelyon17, the scorer is refitted on a random set of fit slides in every split, which adds variance that the formula does not contain, and the pool consists of the 20 slides of the calibration and test parts. The prediction is therefore a lower bound there. The per-model ratio is $2.10$--$2.78$ in three rows and $0.90$ for FMs with Mahalanobis, whose five models range from $0.79$ to $2.66$; the pooled ratios are $2.14$--$3.26$. The Camelyon17 slides come from three hospitals. With hospitals as the groups, $\rho_I$ is $0.023$ ($k$NN) and $0.026$ (Mahalanobis), and the predicted standard deviation is $0.043$ and $0.046$ (medians over all 13 models and their splits). The slide-level prediction, taken the same way over all 13 models, is $0.039$ for both scores (\tableref{tab:rhoI} gives it by backbone family), and the observed standard deviation is $0.075$--$0.134$; with three hospitals, this is descriptive only.

These comparisons have three limits. First, the formula is asymptotic in the number of groups, while the pools here have 7 to 353 groups and calibration uses a median of 4 to 176 of them; $\hat\rho_I$ is biased low when groups are few, so a ratio above 1 is not by itself evidence against the formula. Second, the formula assumes that group size carries no information about alarms, but the correlation between a calibration group's number of images and its alarm rate exceeds $0.3$ in absolute value in $10{,}556$ of $16{,}800$ model--score--split combinations on Camelyon17, BreakHis, capsule and brain MRI and in $1{,}200$ of $6{,}400$ on the four additional datasets. Third, agreement between predicted and observed spread supports clustering as its source but gives no finite-sample guarantee at these group counts, and none of this applies to V0, whose score is fitted on the calibration groups. Cholec80 and MIDOG++ were not analysed because the per-split results this analysis needs were not stored for them.

\begin{table}[!htbp]
\centering\small
\caption{Observed and predicted spread of V1 coverage over 200 random group splits. Scorer: fixed, one scorer for all splits; refit, scorer refitted on random fit slides in every split. $\rho_I$ and SD$_{\text{pred}}$: medians over models and splits; SD$_{\text{obs}}$: standard deviation of coverage over all splits of the row's models. Pooled: SD$_{\text{obs}}$/SD$_{\text{pred}}$. Per model: median over the row's models of each model's observed standard deviation over its 200 splits divided by its median SD$_{\text{pred}}$; this is the ratio quoted in the text. Rows for the additional datasets include models flagged by the accuracy gate; LIMUC FMs are DINOv2-B frozen and fine-tuned. One estimate of $\rho_I$ is negative (DINOv2-B, brain MRI, Mahalanobis, $-0.009$) and enters $D$ as 0.}
\label{tab:rhoI}
\begin{tabular}{@{}llllccccc@{}}
\toprule
Dataset & Backbones & Score & Scorer & $\rho_I$ & SD$_{\text{pred}}$ & SD$_{\text{obs}}$ & Pooled & Per model \\
\midrule
Camelyon17 & CNNs (8) & Maha & refit & 0.071 & 0.041 & 0.134 & 3.26 & 2.78 \\
Camelyon17 & CNNs (8) & $k$NN & refit & 0.054 & 0.036 & 0.112 & 3.14 & 2.10 \\
Camelyon17 & FMs (5) & Maha & refit & 0.052 & 0.035 & 0.075 & 2.14 & 0.90 \\
Camelyon17 & FMs (5) & $k$NN & refit & 0.083 & 0.043 & 0.119 & 2.74 & 2.55 \\
BreakHis & CNNs (12) & Maha & fixed & 0.046 & 0.027 & 0.034 & 1.26 & 1.04 \\
BreakHis & CNNs (12) & $k$NN & fixed & 0.039 & 0.026 & 0.029 & 1.12 & 1.03 \\
BreakHis & FMs (5) & Maha & fixed & 0.031 & 0.023 & 0.026 & 1.12 & 1.07 \\
BreakHis & FMs (5) & $k$NN & fixed & 0.042 & 0.026 & 0.028 & 1.05 & 0.98 \\
Capsule & CNNs (4) & Maha & fixed & 0.089 & 0.058 & 0.094 & 1.63 & 1.29 \\
Capsule & CNNs (4) & $k$NN & fixed & 0.113 & 0.065 & 0.098 & 1.50 & 1.46 \\
Capsule & FMs (2) & Maha & fixed & 0.114 & 0.064 & 0.054 & 0.83 & 0.88 \\
Capsule & FMs (2) & $k$NN & fixed & 0.087 & 0.055 & 0.048 & 0.87 & 0.86 \\
Brain MRI & CNNs (4) & Maha & fixed & 0.314 & 0.054 & 0.063 & 1.17 & 1.17 \\
Brain MRI & CNNs (4) & $k$NN & fixed & 0.289 & 0.052 & 0.066 & 1.26 & 1.35 \\
Brain MRI & FMs (2) & Maha & fixed & 0.043 & 0.028 & 0.032 & 1.14 & 1.15 \\
Brain MRI & FMs (2) & $k$NN & fixed & 0.051 & 0.029 & 0.028 & 0.99 & 1.00 \\
\midrule
BRACS & CNNs (2) & Maha & fixed & 0.066 & 0.020 & 0.016 & 0.77 & 0.79 \\
BRACS & CNNs (2) & $k$NN & fixed & 0.049 & 0.017 & 0.016 & 0.90 & 0.91 \\
BRACS & FMs (2) & Maha & fixed & 0.168 & 0.032 & 0.020 & 0.63 & 0.65 \\
BRACS & FMs (2) & $k$NN & fixed & 0.168 & 0.031 & 0.025 & 0.79 & 0.80 \\
SICAPv2 & CNNs (2) & Maha & fixed & 0.064 & 0.035 & 0.035 & 0.98 & 1.05 \\
SICAPv2 & CNNs (2) & $k$NN & fixed & 0.053 & 0.031 & 0.041 & 1.32 & 1.31 \\
SICAPv2 & FMs (2) & Maha & fixed & 0.082 & 0.038 & 0.028 & 0.75 & 0.78 \\
SICAPv2 & FMs (2) & $k$NN & fixed & 0.088 & 0.040 & 0.030 & 0.77 & 0.82 \\
OCTDL & CNNs (2) & Maha & fixed & 0.350 & 0.020 & 0.017 & 0.87 & 0.88 \\
OCTDL & CNNs (2) & $k$NN & fixed & 0.377 & 0.020 & 0.016 & 0.80 & 0.80 \\
OCTDL & FMs (2) & Maha & fixed & 0.133 & 0.017 & 0.016 & 0.94 & 0.94 \\
OCTDL & FMs (2) & $k$NN & fixed & 0.123 & 0.016 & 0.015 & 0.90 & 0.91 \\
LIMUC & CNNs (2) & Maha & fixed & 0.018 & 0.008 & 0.008 & 1.02 & 1.03 \\
LIMUC & CNNs (2) & $k$NN & fixed & 0.006 & 0.007 & 0.007 & 1.00 & 1.01 \\
LIMUC & FMs (2) & Maha & fixed & 0.015 & 0.007 & 0.008 & 1.05 & 1.05 \\
LIMUC & FMs (2) & $k$NN & fixed & 0.013 & 0.007 & 0.008 & 1.07 & 1.07 \\
Cholec80 & \multicolumn{8}{l}{not run: per-split results not stored} \\
MIDOG++ & \multicolumn{8}{l}{not run: per-split results not stored} \\
\bottomrule
\end{tabular}
\end{table}

\subsection{Further threshold results}
\label{app:threshold-extra}
\paragraph{Case-level view.} In a retrospective case-level simulation that sends a case for review
when more than $10\%$ of its in-distribution images raise an alarm, V0 would send $66\%$ of new
capsule videos, $40\%$ of new BreakHis patients and $36\%$ of new Camelyon17 slides, against
$31\%$, $17\%$ and $14\%$ under V1; the order holds at $5\%$ and $25\%$ (\tableref{tab:cases}).

\paragraph{Subgroups.} Hospital-4 tumour patches of new Camelyon17 slides are flagged
at $0.38$ ($k$NN) against $0.02$ for the same subgroup on fitted slides, and capsule frames
with a reduced mucosal view at $0.78$ against $0.01$ (median model; Appendix~\ref{app:subgroups}).

\paragraph{Further additional datasets and published methods.} \figureref{fig:hero-side} completes
\figureref{fig:hero} with the other four additional datasets and the published methods we rerun.

\begin{figure}[h]
\centering
\includegraphics[width=\linewidth]{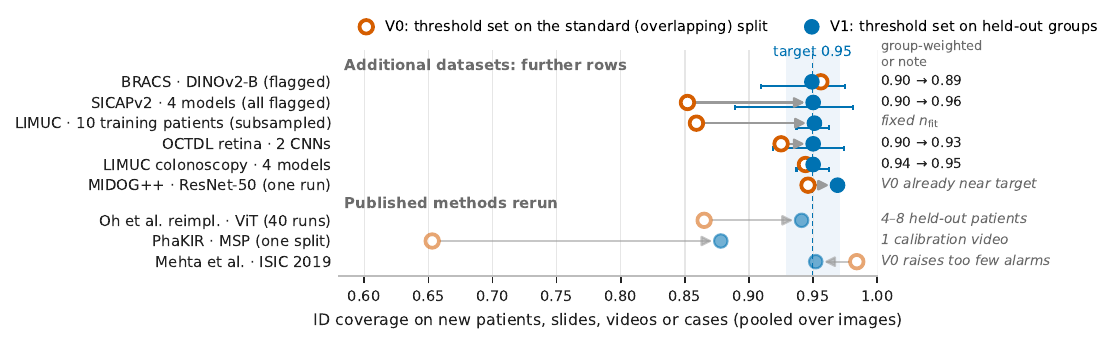}
\caption{Continuation of \figureref{fig:hero}. Top: the procedure applied unchanged to BRACS (flagged DINOv2-B), SICAPv2,
LIMUC with the scorer fitted on 10 of 279 training patients at a fixed number of fit images (median over four models and two scores), OCTDL, LIMUC (all 279 training patients) and MIDOG++ (OCTDL: ResNet-50 and ConvNeXt-T; LIMUC: ResNet-50, ConvNeXt-T, DINOv2-B frozen and fine-tuned; Mahalanobis, seed 42); whiskers: median over models of the 5th and 95th percentile of V1 coverage over
splits; right column: patient-weighted coverage, median over splits. Bottom, drawn lighter:
published methods rerun, whose weight is limited as noted (\sectionref{sec:res-conclusions}).}
\label{fig:hero-side}
\end{figure}

\subsection{Fixing the threshold: further results}
\label{app:fix-extra}
\paragraph{Detection on Camelyon17 and the cost of fewer fit groups.} On Camelyon17, V1 deploys a scorer fitted on half the development slides. At V0's realised coverage, the two detect about the same share of OOD inputs in three of four rows (CNN Mahalanobis TPR $0.680$ vs $0.679$), and V1 detects $0.04$ less in the fourth (FM $k$NN). This comparison is post hoc. The
real cost is that fewer groups are left for fitting: at $0.95$ coverage the scorer fitted on
all 20 development slides detects more in two of four rows (CNN Mahalanobis TPR $0.516$ vs
$0.417$; FM $k$NN $0.251$ vs $0.199$).

\paragraph{Holding patients out costs training data.} Withholding 4 to 12 training groups (two CNNs per dataset, three seeds) moves coverage from $0.62$--$0.90$ under V0 to $0.93$--$0.99$ under V1. It changes accuracy on new BreakHis patients, with about 60 training patients, by $-0.02$ to $+0.01$, but costs up to $0.09$ on Camelyon17, with 30 slides.

\paragraph{Thresholds with a group-level guarantee.} At $\alpha=0.05$, hierarchical conformal prediction and repeated subsampling cannot set a threshold below 19 calibration groups and instead accept every image. This rules them out for every development dataset here, which have $2$--$15$ calibration groups. With 23 groups on SICAPv2 and 35 on BRACS they do set a threshold, but it is conservative, with group-weighted coverage of $0.98$--$1.00$, and it gives up most of the detection. They flag at most $2.5\%$ of near-OOD images, against up to $29\%$ for V1; for UNI on SICAPv2, detection drops from $0.29$ to $0.01$.

\paragraph{CDF pooling.} The CDF pooling of \citet[Method~1, Section~3.2]{dunn2022hierarchical} takes the quantile of the average of the groups' empirical CDFs, so each group carries equal total weight. Up to the discrete quantile convention, it is our group-weighted variant, and the two thresholds coincide in $99.6\%$ of splits. It centres group-weighted coverage at $0.95$--$0.96$ on BRACS. Where patient sizes differ, however, it moves image-level coverage off target: $0.87$ for ResNet-50 $k$NN on SICAPv2 and $0.96$--$0.99$ on BRACS. A study must therefore choose its target, images or patients; V1 targets the images a monitor acts on.

\paragraph{Combined rule (post hoc).} Where groups are uneven, taking the lower of the V1 and CDF-pooling thresholds in each split keeps both targets near $0.95$. On BRACS this gives $0.96$--$0.98$ for images and $0.95$ for patients, and on capsule it gives $0.96$ and $0.95$. The cost in detection is small (BRACS atypia $0.05\to0.03$--$0.04$), and elsewhere little changes (\tableref{tab:dual}). Like V1, this rule centres the median coverage, while single splits can still miss.

\paragraph{How many patients to hold out.} Ten calibration groups was a design choice made on the development datasets and used where the cohort allowed (Camelyon17, MIDOG++ and more on the additional datasets). Capsule (2--5 of 7 unseen videos per split) and BreakHis (7--9 of 16) had fewer, and the published-method reruns had fewer still. Ten is not sufficient: precision grows with the number of groups, and even 15 do not keep $95\%$ of draws within $\pm0.02$ of the target (\figureref{fig:alarms}b).

\subsection{Additional datasets: further results}
\label{app:external}
\paragraph{SICAPv2, MIDOG++ and near-OOD detection.} SICAPv2 has 93 prostate patients with ID patches, and every model is flagged, with accuracy of $0.71$--$0.79$ on new patients and $0.95$--$0.99$ on seen ones. For three models, V0 covers $0.71$--$0.88$ and V1 covers $0.94$--$0.95$ (Mahalanobis and $k$NN), with $0.88$--$0.99$ over splits (median over models of the 5th--95th percentiles). Over seeds 42--44, the two fine-tuned CNNs fail the accuracy gate in all six runs (accuracy $0.71$--$0.79$) and are flagged, as in \tableref{tab:backbone}; V0 covers $0.71$--$0.87$ and V1 $0.91$--$0.95$ (Mahalanobis and $k$NN). On BRACS, both CNNs pass the gate in all six runs, with V1 $0.91$--$0.98$ over splits (5th--95th percentiles) and $0.92$--$0.94$ patient-weighted. On BRACS, the share of new ID patients that the $10\%$ review rule would send falls from $0.53$--$0.68$ under V0 to $0.21$--$0.32$ under V1. With every BRACS patient weighted equally, coverage rises from $0.68$--$0.84$ under V0 to $0.86$--$0.93$ under V1 for seed 42, and for the two CNNs over seeds 42--44 from $0.83$--$0.86$ to $0.92$--$0.94$. On MIDOG++, V0 was already near target at $0.94$--$0.95$, against $0.96$--$0.98$ for V1, so this dataset shows only that the procedure did not under-cover. DINOv2-B's leaky threshold was already near target on BRACS and SICAPv2, as on Camelyon17; we did not predict this and cannot yet explain it. At V1, the detectors catch few of the held-out near-OOD categories: $0.2$--$29\%$ of SICAPv2 Gleason~5 patches and $1.5$--$9\%$ of BRACS atypia tiles. This reflects a limit of the detectors on near-OOD tissue; the threshold only fixes how many ID images pass. Two checks were added post hoc. On BRACS, V0 of the three unflagged models is $0.84$--$0.89$ (Mahalanobis, seed 42) when the largest training patient ($11\%$ of tiles) is left out of the seen images, against $0.83$--$0.88$ with it; for the two CNNs over seeds 42--44 the leave-out range is $0.87$--$0.90$ against $0.86$--$0.89$. On SICAPv2, V0 stays at $0.70$--$0.86$ when only whole held-out slides serve as seen images (Mahalanobis and $k$NN).

\paragraph{OCTDL and LIMUC.} On OCTDL, frozen DINOv2-B and -L are flagged (balanced accuracy $0.42$ and $0.38$); the fine-tuned models pass. V0 covers $0.916$--$0.948$ for the two CNNs (Mahalanobis and $k$NN) and $0.935$--$0.955$ for fine-tuned DINOv2-B over three seeds; V1 covers $0.947$--$0.952$. With every patient weighted equally, CNN V1 coverage is $0.93$--$0.94$. All 259 seen images come from training patients. Twelve training images have a feature-identical copy (cosine $\geq 0.9999$ in ImageNet features, same label) under another patient ID, and 14 of 940 unseen images match a training image; removing them leaves V0 and V1 unchanged at two decimals. With near-duplicates removed by the rule of Appendix~\ref{app:retrain}, the median MSP $\Deltabb$ is $+0.020$ ($z = 3.0$; $+0.017$ and $z = 2.5$ when only exact copies are removed). Seen sets disjoint by eye would leave at most 5 images per cell and were not analysed. On LIMUC, V0 covers $0.934$--$0.962$ over four models and four scores (Mahalanobis, $k$NN, MSP, Energy), with fine-tuned DINOv2-B above target, and V1 covers $0.950$--$0.951$. Only one of 1{,}106 seen images is a near-duplicate (cosine $>0.98$) of a training image of the same patient, and removing it leaves V0 unchanged. On LIMUC, seeds 43 and 44 pass the accuracy gate and give V0 of $0.93$--$0.96$ and V1 of $0.95$. The scorer channel $\Deltafit$ is $0.0015$--$0.025$ (Mahalanobis), against a first-order prediction of $0.002$--$0.005$; it is underestimated up to $8.3$-fold (DenseNet-121, seed 43; $6.1$--$8.3$ over its three seeds, $6.7$ for frozen DINOv2-B) and overestimated for fine-tuned DINOv2-B ($0.0015$ against $0.0020$). The backbone channel separates from the placebo, with a small effect: median $\Deltabb$ is $+0.024$ for MSP ($z=6.29$; 8 of 18 cells with $z\ge2$), $+0.027$ for Mahalanobis ($z=7.07$; 9 of 18) and $+0.014$ for $k$NN ($z=3.67$; 3 of 18) over 18 cells (three CNNs including DenseNet-121, three seeds, two folds), all passing the accuracy gate; DenseNet-121 cells give MSP $+0.002$ to $+0.041$; one cell (ResNet-50, seed 42, fold 0) is negative (MSP $-0.008$). An earlier version of this analysis scored seen patients that were outside the half the model was trained on, which diluted $\Deltabb$ toward 0 (MSP $+0.006$, Mahalanobis $+0.010$, placebo $p$ $0.67$ and $0.42$); no other dataset used that code. DenseNet-121 (seeds 42--44) passes the accuracy gate in all three seeds; V0 covers $0.94$--$0.96$ and V1 $0.95$ (Mahalanobis and $k$NN), and its Mahalanobis $\Deltafit$ is $0.0185$ against a first-order prediction of $0.0023$--$0.0030$ ($k$NN $0.0106$, ViM $0.0377$). V0 stays at $0.92$--$0.95$ over fine-tuning epochs. With the backbone trained on 20 patients (three random draws), V0 at epoch 0 covers $0.81$--$0.95$ (two CNNs, two scores) and shows no consistent trend with fine-tuning: from epoch 0 to 50, Mahalanobis V0 changes by $-0.10$ to $+0.07$ across draws, and most checkpoints after epoch 0 are flagged; on LIMUC the effect comes from the number of training patients. Cross-fitting the scorer (V2) under-covers for the fine-tuned CNNs ($0.65$--$0.83$) and is close to target for DINOv2-B ($0.94$--$0.97$). In the patient dose of \figureref{fig:epochs}d, the seen set shrinks with $G$ (29--55 images at $G=10$), so a single V0 is noisier at small $G$, but 23 of the 24 cells at $G=10$ (four models, two scores, three draws) fall below $0.95$, and 20 below $0.93$. Without fixing the number of fit images, the medians are almost the same. Retraining ResNet-50 on $G$ patients mostly gives the same direction, but all but one of the models with $G\le40$ are flagged (accuracy $0.75$--$0.80$). Capping images per training patient at a fixed total number of fit images moves V0 by at most $0.013$ ($0.935$--$0.948$ for 54 to 271 patients). At V1, the CNN scores detect $31$--$45\%$ of OCTDL near-OOD images (RAO, RVO, VID) from patients outside training. On LIMUC, all models detect only $0.2$--$6\%$ of Mayo~3 images, which are too close to Mayo~2 to serve as near-OOD. With a median of 176 calibration patients, the group-level methods set a threshold on OCTDL. For the CNNs it covers $0.96$--$0.97$ and detects up to $0.16$ less near-OOD than V1.

\paragraph{Cholec80.} ResNet-50, ConvNeXt-T and frozen DINOv2-B are flagged in every seed (accuracy on unseen videos $0.69$--$0.77$, balanced accuracy $0.55$--$0.73$). The frozen model's linear head is a closed-form least-squares fit on fixed features, so seeds 42--46 give one identical result (accuracy $0.689$). Fine-tuned DINOv2-B passes in seeds 42, 44, 45 and 46 (accuracy $0.80$--$0.81$, balanced accuracy $0.75$--$0.77$) and is flagged in seed 43 ($0.79$). Over all models and seeds, V0 covers $0.86$--$0.94$ for Mahalanobis and $k$NN and $0.91$--$0.94$ for MSP and Energy, which are not fitted on features; V1 covers $0.947$--$0.950$ for Mahalanobis and $k$NN and $0.949$--$0.951$ for MSP and Energy, and V1-PAC $0.95$--$0.96$. The scorer channel $\Deltafit$ (Mahalanobis, seed 42) is $0.041$--$0.178$, against a first-order prediction of $0.006$--$0.020$; it is underestimated six- to ninefold, and the prediction orders the two largest cells correctly. For fine-tuned DINOv2-B in seeds 45 and 46 and for the frozen model, the prediction falls short by a similar factor ($7.9$--$9.1$; observed $0.037$--$0.065$, predicted $0.005$--$0.008$). Fine-tuning does not open the backbone channel here: from epoch 0 to 50 (seed 42), ResNet-50 Mahalanobis V0 rises from $0.87$ to $0.93$ and ConvNeXt-T stays at $0.89$--$0.91$ (both flagged). With the seed-42 backbones and the scorer fitted on $G$ of the 40 training videos at a fixed number of fit images (688--1{,}375), the median V0 over draws is $0.79$--$0.86$ at $G=5$, where it varies most between draws, and $0.86$--$0.94$ from $G=10$ to $40$ (four models, two scores); V1 stays at $0.95$. Cross-fitting the scorer (V2) covers $0.96$--$0.97$ for three models and $0.93$ for ConvNeXt-T. With 20 calibration videos (seed 42), HCP cannot set a threshold in $5.5$--$8.5\%$ of splits and repeated subsampling in $22\%$; where they set one, they cover $0.997$--$0.998$ and detect at most $2\%$ of near-OOD frames, while pooled CDFs track V1. For fine-tuned DINOv2-B (seeds 42, 44, 45 and 46), V1 detects $20$--$34\%$ of packaging frames from unseen videos, against $40$--$69\%$ under V0, mostly because V0 also rejects more ID frames. On all six additional datasets V0 and V1 use the same fitted score, so their OOD AUROC is identical; they differ only in coverage and TPR at the threshold.

\section{Case-level view and a threshold for both targets (post hoc)}
\label{app:cases}
\tableref{tab:cases} reads the per-group false-alarm rates of the threshold analyses as a review
rule that sends a whole case when more than $5$, $10$ or $25\%$ of its in-distribution images
raise an alarm. It is a retrospective simulation that does not measure workload, and in-distribution
cases include both diagnostic classes. \tableref{tab:dual} takes, in each split, the lower of the
V1 and CDF-pooling (group-weighted) thresholds, so that both image-level and group-weighted
coverage are at least those of either; it was added after the six variants of
\sectionref{sec:fix} were compared and is not a replacement for V1.

\begin{table}[h]
\centering
\caption{Share of new in-distribution cases (\%) whose false-alarm rate exceeds each cut-off,
V0 $\to$ V1; pooled over models, both scores and 200 splits. $^\ast$Three models above the
accuracy gate. $^\dagger$All models below it.}
\label{tab:cases}
\begin{tabular}{@{}llccc@{}}
\toprule
Dataset & Case & $>5\%$ & $>10\%$ & $>25\%$ \\
\midrule
Capsule video & video & 81 $\to$ 41 & 66 $\to$ 31 & 48 $\to$ 15 \\
BRACS$^\ast$ & patient & 85 $\to$ 44 & 65 $\to$ 25 & 29 $\to$ 9 \\
BreakHis & patient & 64 $\to$ 39 & 40 $\to$ 17 & 9 $\to$ 3 \\
Camelyon17 & slide & 65 $\to$ 30 & 36 $\to$ 14 & 11 $\to$ 4 \\
SICAPv2$^\dagger$ & patient & 40 $\to$ 22 & 27 $\to$ 10 & 12 $\to$ 2 \\
Brain MRI & patient & 30 $\to$ 29 & 17 $\to$ 19 & 7 $\to$ 7 \\
\bottomrule
\end{tabular}
\end{table}

\begin{table}[h]
\centering
\caption{V1, CDF pooling and their lower ("dual") threshold: image-level coverage / group-weighted
coverage / near-OOD TPR, median over models of the per-model median over splits.
$^\ast$Three models above the accuracy gate.}
\label{tab:dual}
\begin{tabular}{@{}llccc@{}}
\toprule
Dataset & Score & V1 & CDF pooling & dual \\
\midrule
Capsule video & Maha & 0.95 / 0.94 / 0.06 & 0.96 / 0.95 / 0.05 & 0.96 / 0.95 / 0.05 \\
Capsule video & $k$NN & 0.95 / 0.93 / 0.03 & 0.95 / 0.94 / 0.02 & 0.96 / 0.95 / 0.02 \\
BRACS$^\ast$ & Maha & 0.95 / 0.92 / 0.05 & 0.98 / 0.95 / 0.03 & 0.98 / 0.95 / 0.03 \\
BRACS$^\ast$ & $k$NN & 0.95 / 0.93 / 0.05 & 0.96 / 0.95 / 0.04 & 0.96 / 0.95 / 0.04 \\
BreakHis & Maha & 0.95 / 0.95 / 0.09 & 0.95 / 0.95 / 0.08 & 0.96 / 0.96 / 0.08 \\
BreakHis & $k$NN & 0.95 / 0.95 / 0.09 & 0.95 / 0.95 / 0.08 & 0.95 / 0.95 / 0.08 \\
Camelyon17 & Maha & 0.95 / 0.96 / 0.37 & 0.95 / 0.95 / 0.47 & 0.96 / 0.96 / 0.37 \\
Camelyon17 & $k$NN & 0.96 / 0.96 / 0.38 & 0.95 / 0.95 / 0.41 & 0.96 / 0.96 / 0.38 \\
Brain MRI & Maha & 0.95 / 0.95 / 0.39 & 0.96 / 0.96 / 0.35 & 0.97 / 0.97 / 0.33 \\
Brain MRI & $k$NN & 0.95 / 0.95 / 0.45 & 0.96 / 0.96 / 0.35 & 0.96 / 0.96 / 0.32 \\
\bottomrule
\end{tabular}
\end{table}

\section{Data provenance and reference standards}
\label{app:provenance}
\tableref{tab:provenance} lists, for every dataset, where the images come from, how the
labels used as reference standard were obtained, the group used for splitting, and whether
its OOD set is external (another site or device) or a held-out class from the same source.
All evaluation populations are internal and group-disjoint unless marked. Group identifiers
come from released metadata (patient, slide, lesion, video or case fields), never from image
matching, except the ChestMNIST audit in Appendix~\ref{app:audit}.

\begin{longtable}{@{}l>{\raggedright\arraybackslash}p{4.0cm}>{\raggedright\arraybackslash}p{4.0cm}>{\raggedright\arraybackslash}p{3.2cm}@{}}
\caption{Provenance, reference standard and evaluation populations.}\label{tab:provenance}\\
\toprule
Dataset & Source & Reference standard (task) & OOD set \\
\midrule
\endfirsthead
\toprule
Dataset & Source & Reference standard (task) & OOD set \\
\midrule
\endhead
\bottomrule
\endfoot
Camelyon17 & Lymph-node WSIs, five Dutch hospitals; WILDS patches~\cite{bandi2019camelyon17,koh2021wilds} & Pathologist region annotations of metastases (tumour vs normal patch) & Hospital 2, \emph{external site} \\
BreakHis & 82 patients, one Brazilian laboratory, four magnifications~\cite{spanhol2016breakhis} & Pathology diagnosis of the biopsy (benign vs malignant) & Held-out subtypes, same source \\
ISIC 2019 & Dermoscopy, HAM10000 (Vienna, Queensland), BCN20000 (Barcelona) and MSK~\cite{tschandl2018ham,combalia2019bcn} & Histopathology for most lesions, otherwise expert consensus or follow-up (diagnosis) & DF + VASC, same source \\
DermaMNIST & HAM10000 resized~\cite{yang2022medmnist} & As HAM10000 & PAD-UFES-20, smartphone images, Brazil~\cite{pacheco2020padufes}, \emph{external site and device} \\
Brain MRI & Contrast-enhanced T1 slices, 233 patients, two Chinese hospitals~\cite{cheng2015brain} & Tumour type released with the dataset (glioma vs pituitary) & Held-out meningioma, same source \\
Capsule & Kvasir-Capsule videos, one Norwegian hospital~\cite{smedsrud2021kvasir} & Frame findings labelled by medical experts & Held-out angiectasia, same source \\
NIH CXR14 & Chest radiographs, NIH Clinical Center~\cite{wang2017chestxray} & Labels mined from radiology reports & Shenzhen~\cite{jaeger2014shenzhen}, \emph{external site} \\
Kermany OCT & Retinal OCT, several eye centres~\cite{kermany2018oct} & Tiered expert grading & Held-out drusen, same source \\
MIDOG++ & Mitosis crops of six human and canine tumour types, several laboratories~\cite{aubreville2023midogpp} & Multi-expert consensus labels: mitotic figure (6{,}257 crops) vs imposter, a non-mitotic look-alike (7{,}378) & Canine lymphoma, held-out tumour type; \emph{additional dataset} \\
SICAPv2 & Prostate biopsies, 155 slides of 95 patients (93 with ID patches), one Spanish hospital; released $512$-px patches~\cite{silvarodriguez2020sicap} & Pathologist Gleason annotations (non-cancerous vs Gleason 3--4) & Gleason~5, held-out grade; \emph{additional dataset} \\
BRACS & Breast RoIs from 547 slides, one Italian institute; we cut $224$-px tiles at $20\times$~\cite{brancati2022bracs} & Pathologist RoI labels (benign: N, PB, UDH vs malignant: DCIS, IC) & Atypia (FEA, ADH), held-out category; \emph{additional dataset} \\
OCTDL & Retinal OCT B-scans, 820 patients (708 with ID images), Russia~\cite{kulyabin2024octdl}. 12 training images duplicate an image of another patient (Appendix~\ref{app:external}). & Diagnosis labels released with the dataset (AMD, DME, ERM, normal) & RAO, RVO, VID, held-out classes; \emph{additional dataset} \\
LIMUC & Colonoscopy images, 564 ulcerative-colitis patients (556 with ID images), one Turkish hospital~\cite{polat2023limuc} & Mayo endoscopic score by two gastroenterologists, a third resolving disagreement (Mayo 0 vs 1--2) & Mayo 3, held-out class; \emph{additional dataset} \\
Cholec80 & Laparoscopic cholecystectomy videos, 80 patients (one video each, 13 surgeons), Strasbourg~\cite{twinanda2017endonet} & Surgical phase annotations released with the dataset (six ID phases) & Gallbladder packaging, held-out phase; Kvasir-Capsule frames (far); \emph{additional dataset} \\
\end{longtable}

\paragraph{MIDOG++ (additional dataset).} The procedure (V1, its group-count choice and the
deployment scorer) was applied unchanged; nothing was tuned on MIDOG++. Cases are the groups (the release has no patient field). Of 353 cases, 55
canine-lymphoma cases form the OOD set; the remaining 298 cases (13{,}635 crops) were split
by case into training, model-selection, seen and unseen roles; 74 unseen cases served as
calibration groups. Four backbones (ResNet-50, ConvNeXt-T fine-tuned; UNI, DINOv2-B frozen)
were run once; the ResNet-50 unseen-case accuracy is $0.82$, above the $0.8$ gate.

\paragraph{SICAPv2 and BRACS (additional datasets).} Licences: CC~BY~4.0 (SICAPv2) and CC~BY-NC~4.0
(BRACS). Groups are patients; neither the released splits nor any parameter were used. Patients
were split once by patient into training (half) and unseen (half), and the unseen patients
200 times into calibration and new groups, exactly as in the development analysis; the four
backbones and the training recipe are those of MIDOG++. SICAPv2: 93 patients with ID patches
(median 63 patches per patient, up to 1{,}727); the seen images of a training patient are a
whole held-out slide for the 10 patients with several slides and 20\% of the patches otherwise,
of which 42\% touch a training patch (hence the post hoc check in \sectionref{sec:fix});
median $|C|=23$. BRACS: 4{,}539 RoIs from 142 patients give 41{,}242 tiles (625 small RoIs give
none); tiles per patient range from 1 to 4{,}647 (median 104), the largest patient is a training
patient and the five largest hold $26.5\%$ of all tiles; seen images are whole held-out RoIs of
training patients; 69 patients train the models and 69 are unseen, of which a median of 35
calibrate V1.

\paragraph{OCTDL and LIMUC (additional datasets).} Licences: CC~BY~4.0 (both). Groups are patients; splits and roles follow BRACS, and any official split was ignored. OCTDL (version~2): 1{,}865 ID images of 708 patients (median 2 images per patient, at most 10); B-scans are read as grayscale, padded to square and resized to $224$~px; 355 patients train the models (259 seen images) and 353 are unseen, of which a median of 176 calibrate V1. Models: ResNet-50 and ConvNeXt-T fine-tuned, DINOv2-B and -L frozen with a linear head, and DINOv2-B fine-tuned (seeds 42--44). LIMUC: 10{,}393 ID images of 556 patients; 279 patients train the models (1{,}106 seen images) and 277 are unseen. Models: ResNet-50, ConvNeXt-T, DINOv2-B frozen, DINOv2-B fine-tuned and DenseNet-121 (seeds 42--44). A model is flagged if its accuracy on unseen patients is below $0.8$ or its balanced accuracy below $0.6$.

\paragraph{Cholec80 (additional dataset).} Licence: CC~BY-NC-SA~4.0. Groups are videos, one patient each. We take one frame every 5~s with its phase label (36{,}901 frames; 148--1{,}199 per video, median 419). The ID task is six-phase recognition from single frames, without temporal context; gallbladder-packaging frames are near-OOD and Kvasir-Capsule frames far-OOD. 40 videos train the models and 40 are unseen; C and T hold 20 each, one more than the 19 groups the group-level methods need. In each training video, one contiguous block of $20\%$ of the ID frames is seen (3{,}487 frames) and another of $10\%$ selects the checkpoint, and 60~s of frames on each side of both blocks are removed from training. Models: ResNet-50, ConvNeXt-T and DINOv2-B fine-tuned (seeds 42--44), DINOv2-B frozen with a linear head (seed 42). Seven frames ($0.02\%$) have a same-video neighbour with cosine similarity above $0.98$, and no seen frame has such a neighbour in training.

\paragraph{Groups and images per role.} \tableref{tab:flow} gives the counts used by the threshold analyses, read from the result files. Unseen groups are split 200 times into calibration ($C$) and new ($T$) groups. Groups not listed (for example BreakHis patients outside the 56 + 16, or brain MRI patients outside the 108 + 30) are not traced in the result files we checked, and we could not find role counts for Kermany OCT.

\begin{table}[tbp]
\centering
\caption{Groups and images per role in the threshold analyses (ResNet-50 cell; all cells of a dataset share the split). Seen: held-out images of training groups. OOD: near-OOD images. Camelyon17 is not listed because its roles are redrawn in every split: of its 30 ID slides, 10 fit the scorer, 10 calibrate V1 and 10 are new (\sectionref{sec:data}).}
\label{tab:flow}
\begin{tabular}{@{}lrrrrrrr@{}}
\toprule
 & \multicolumn{3}{c}{Groups} & \multicolumn{4}{c}{Images} \\
\cmidrule(lr){2-4}\cmidrule(lr){5-8}
Dataset & ID & Train & Unseen & Train & Seen & Unseen & OOD \\
\midrule
BreakHis & 72 & 56 & 16 & 3{,}661 & 1{,}017 & 1{,}811 & 1{,}013 \\
Brain MRI & 151$^c$ & 108 & 30 & 1{,}044 & 343$^a$ & 450 & 708 \\
Capsule & 37$^c$ & 27 & 7 & 23{,}530 & 5{,}042 & 4{,}663 & 866 \\
Kermany OCT & 4{,}829$^c$ & 4{,}240 & 557 & 67{,}381 & 664 & 836 & 9{,}490 \\
BRACS & 138$^b$ & 69 & 69 & 16{,}362 & 4{,}430 & 12{,}576 & 5{,}771 \\
Cholec80 & 80 & 40 & 40 & 10{,}341 & 3{,}487 & 17{,}933 & 1{,}519 \\
\bottomrule
\end{tabular}

\smallskip
{$^a$After dropping 4 seen images whose group had no training image. $^b$Of 142 patients; 4 have only atypia (near-OOD) tiles. $^c$Groups in neither the training nor the unseen role appear only in the seen, validation or checkpoint sets: 13 in brain MRI (171 images), 3 in capsule (1{,}870) and 32 in Kermany OCT (38).}
\end{table}

\paragraph{Reproducibility.} Rebuilding the analysis from a fresh clone of its repository, using only the
commands in the README, reproduced the Camelyon17 scorer-channel results and the
slide-level threshold summary: maximum absolute difference $1.4\times10^{-8}$ in AUROC
($0$ for Mahalanobis), identical slide partitions, and a byte-identical summary file. \texttt{crossfit-ood} (\url{https://github.com/TranDucVinh-20225538/crossfit-ood}) reports a split's group leak rate, leaky and cross-fitted AUROC with refit-aware intervals, and threshold coverage on held-out groups. We used version 0.0.3.dev0 with a patch in the analysis repository; release 0.1.0 reproduces it on synthetic test data to within $10^{-9}$.

\clearpage
\section{Literature survey}
\label{app:survey}
\paragraph{Frame.} Medical OOD-detection and uncertainty papers from MIDL, MICCAI, IEEE TMI
and Medical Image Analysis, 2022--2025, found by a Semantic Scholar venue-filtered search and
the MIDL (PMLR) and MICCAI 2024--2025 open-access paper lists. Inclusion: an image-level
classifier with an OOD or uncertainty monitor evaluated on in-distribution data. Excluded:
anomaly detection trained on healthy scans only, and segmentation, landmark or reconstruction
uncertainty. Thirty papers were eligible; six (four MedIA, two MICCAI) had no retrievable full
text and were excluded, so MedIA is under-represented. The analysed set is 24 papers with 34
paper--dataset rows; a row may group several datasets that the paper evaluates the same way.

\paragraph{Coding.} The first author (D.-V.~Tran) performed the screening, full-text coding and code reading.
For each dataset on which
ID performance is evaluated, we coded whether the evaluation split is group-disjoint: \emph{yes} when the paper states a patient-, slide-,
lesion- or video-level split, or an independent test site; \emph{no} only with an explicitly
image-level split on data with several images per group, code evidence, or a known-leaky
official split; \emph{unclear} otherwise, including bare ratios such as ``90:10''. An official test split that the dataset documentation states comes from separate patients or centres counts as \emph{yes}. Public code
was read where available (8 repositories). A paper's code is its worst dataset. On a
second pass the rule was applied strictly to all rows, which moved
four rows to \emph{unclear} and one to \emph{yes}. A third pass recoded four rows: Mehrtens et al.'s TCGA-CRC row
to \emph{yes} (test slides are held out by centre and the rest split by slide), Gu et al.'s TMED-2 row to \emph{yes}
(the official split is by patient), Silva-Rodr\'iguez et al.\ to \emph{no} (their code splits FIVES, 800 images of
573 subjects, at random by image), and Oh et al.'s BreakHis row to \emph{unclear}, because ``samples'' is not stated to mean images.

\paragraph{Evidence.} Koch et al.\ use Camelyon17 patches from WILDS but
define their own split, excluding test slides from training and validation, so they are
coded \emph{yes} although the WILDS \texttt{\detokenize{id_val}} split is leaky. Because the claim is about what papers state, every
code rests on a quoted passage or a code link, recorded in the coding table of the code
repository, so each row can be checked against the paper. All rows were coded by one person, with no second coder, so we
cannot report agreement, and some codes may be wrong.

\paragraph{Result.} 10 papers are \emph{yes} for every dataset; 13 are \emph{unclear} for at
least one dataset; 2 are shown, from their code, to split by image: Mehta et al.\ on ISIC 2019
(its other dataset is \emph{unclear}) and Silva-Rodr\'iguez et al.\ on FIVES. The worst-dataset code
in \tableref{tab:survey} is therefore 10 yes, 12 unclear and 2 no. The survey measures
reporting: an \emph{unclear} paper may well have split by patient, so it does not show leakage. \tableref{tab:survey} lists the papers and codes.

\begin{longtable}{@{}p{6.4cm}p{1.5cm}p{4.6cm}l@{}}
\caption{The 24 surveyed papers. Per-dataset codes in brackets; last column: paper code
(worst dataset).}\label{tab:survey}\\
\toprule
Paper & Venue & Datasets (code) & Paper \\
\midrule
\endfirsthead
\toprule
Paper & Venue & Datasets (code) & Paper \\
\midrule
\endhead
\bottomrule
\endfoot
Lu et al.: Improving Trustworthiness of AI Disease Severity Rating in Medical Imaging with Ordinal Conformal Prediction Sets & MICCAI 2022 & in-house lumbar MRI [yes] & yes \\
Mehta et al.: Out-of-Distribution Detection for Long-tailed and Fine-grained Skin Lesion Images & MICCAI 2022 & in-house tele-dermatology [unclear]; ISIC 2019 [no] & no \\
Koch et al.: Hidden in Plain Sight: Subgroup Shifts Escape OOD Detection & MIDL 2022 & Camelyon17 [yes] & yes \\
Liu et al.: Detecting Out-of-Distribution via an Unsupervised Uncertainty Estimation for Prostate Cancer Diagnosis & MIDL 2022 & in-house bpMRI [yes] & yes \\
Graham et al.: Unsupervised 3D out-of-distribution detection with latent diffusion models & MICCAI 2023 & CROMIS head CT [yes] & yes \\
Mishra et al.: Dual Conditioned Diffusion Models for Out-of-Distribution Detection: Application to Fetal Ultrasound Videos & MICCAI 2023 & PULSE fetal US [unclear] & unclear \\
Narayanaswamy et al.: Know Your Space: Inlier and Outlier Construction for Calibrating Medical OOD Detectors & MIDL 2023 & ISIC 2019 [unclear]; MedMNIST [unclear] & unclear \\
de Vente et al.: Uncertainty-aware multiple-instance learning for reliable classification: Application to OCT & MedIA 2023 & Heidelberg OCT [yes] & yes \\
Mehrtens et al.: Benchmarking common uncertainty estimation methods with histopathological images under domain shift and label noise & MedIA 2023 & Camelyon17 [yes]; TCGA-CRC [yes] & yes \\
{\c{C}}all{\i} et al.: FRODO: An In-Depth Analysis of a System to Reject Outlier Samples From a Trained Neural Network & TMI 2023 & in-house adult PA CXR [yes] & yes \\
Chen et al.: Modeling and Understanding Uncertainty in Medical Image Classification & MICCAI 2024 & ISIC 2018; BloodMNIST; OrganCMNIST [unclear] & unclear \\
Gu et al.: Reliable Multi-View Learning with Conformal Prediction for Aortic Stenosis Classification in Echocardiography & MICCAI 2024 & TMED-2 [yes]; AS Private echo videos [yes] & yes \\
Konuk et al.: A framework for assessing joint human-AI systems based on uncertainty estimation & MICCAI 2024 & OMLC-RS ovarian US [yes] & yes \\
Oh et al.: Are We Ready for Out-of-Distribution Detection in Digital Pathology? & MICCAI 2024 & BreakHis [unclear]; NCT-CRC [yes] & unclear \\
Ren et al.: SkinCON: Towards consensus for the uncertainty of skin cancer sub-typing through DRAPS & MICCAI 2024 & ISIC 2019 [unclear] & unclear \\
Zou et al.: Confidence-aware multi-modality learning for eye disease screening & MedIA 2024 & OCT + near-IR fundus [unclear]; AMD/PCV [yes] & unclear \\
Chhetri et al.: NERO: Explainable OOD Detection with Neuron-level Relevance in Gastrointestinal Imaging & MICCAI 2025 & Kvasir-v2; GastroVision [unclear] & unclear \\
Doorenbos et al.: Iterative Deployment Exposure for Unsupervised Out-of-Distribution Detection & MICCAI 2025 & NIH CXR14 [unclear]; Kaggle DR fundus [unclear]; MURA [unclear] & unclear \\
Ju et al.: Delving into Out-of-Distribution Detection with Medical Vision-Language Models & MICCAI 2025 & FIVES; ISIC 2019; LC25000; COVID-19 [unclear] & unclear \\
Lai et al.: Hierarchical Vision-Language Learning for Medical Out-of-Distribution Detection & MICCAI 2025 & Skin40 [unclear]; ISIC 2019 [unclear]; NCT-CRC [yes] & unclear \\
Silva-Rodr\'iguez et al.: Trustworthy Few-Shot Transfer of Medical VLMs through Split Conformal Prediction & MICCAI 2025 & medical VLM transfer benchmarks [no] & no \\
Wong et al.: Influence of Classification Task and Distribution Shift Type on OOD Detection in Fetal Ultrasound & MICCAI 2025 & SONAI fetal US [unclear] & unclear \\
Yan et al.: Global and Local Vision-Language Alignment for Few-Shot Learning and Few-Shot OOD Detection & MICCAI 2025 & Skin40 [unclear] & unclear \\
Yang et al.: Enhancing AI-assisted Stroke Emergency Triage with Adaptive Uncertainty Estimation & MICCAI 2025 & in-house ER stroke videos [yes] & yes \\
\end{longtable}

\end{document}